\def\withaisection{}
\documentclass[11pt]{article}

\IfFileExists{acl.sty}{%
  \usepackage[preprint]{acl}%
}{%
  \usepackage[margin=1in]{geometry}%
  \usepackage[round]{natbib}%
}
\usepackage[T1]{fontenc}
\usepackage[utf8]{inputenc}
\usepackage{microtype}
\usepackage{times}
\usepackage{booktabs}
\usepackage{array}
\usepackage{placeins}
\usepackage{float} % [H]: each table and figure sits where it is discussed
\usepackage{multirow}
\usepackage{xcolor}
\usepackage{colortbl}
\definecolor{heat}{RGB}{176,42,20}
\usepackage{amsmath}
\usepackage{graphicx}
\usepackage{pgfplots}
\pgfplotsset{compat=1.17}
\usepackage{url}

\IfFileExists{hyperref.sty}{\usepackage[hidelinks]{hyperref}}{}

\newcommand{\pp}{\,pts}
\definecolor{clefflash}{HTML}{1F5FD6}% blue
\definecolor{qwennine}{HTML}{D62728}% red
\definecolor{clef}{HTML}{F2C200}% yellow
\definecolor{qwen27}{HTML}{8E2BB8}% purple
\definecolor{qwencot}{HTML}{1E9E3A}% green
\definecolor{qwencotbig}{HTML}{00A3A3}% teal

\title{Is a Decision Model a Less Biased Judge Than Its Backbone?}

\author{Mohammed Samiuddin \and Maaz Malik \and Mohammed Abdul Wahab \and Dr.\ Tasneem Bano Rehman \\
  Department of Computer Science and Engineering, \\
  Muffakham Jah College of Engineering and Technology (MJCET), Hyderabad, India}

\date{}

\begin{document}
\maketitle

\begin{abstract}
Language models are used as \emph{judges} to pick the better of two answers, but such judges are biased. A \emph{decision model} is a
language model trained further to return a probability for each option instead of writing text; the model it was
trained from is its \emph{backbone}. To find out whether a decision model is a less biased judge than its backbone, we compare
Cloudflare's
Clef-flash with Qwen3.5-9B, and Clef with Qwen3.8-27B. Both comparisons use 3,646 answer pairs from five benchmarks, judged in both
orders, unchanged and with misleading cues: a false claim that most people prefer the wrong answer, model names written on the answers, or an
unrelated sentence added to the right answer. When the backbone is read from its first token, the decision model is about as accurate as the backbone. The decision model also
changes its pick less often when the answers are swapped (21.4\% vs.\ 29.9\% of pairs at 9B, 12.9\% vs.\ 23.5\% at
27B), and is misled less by model names and by the popularity claim (8.1\% vs.\ 31.8\% of right verdicts turn wrong, and 13.0\% vs.\
20.5\%). When the backbone instead writes its reasons first (chain-of-thought, or CoT), the decision model's advantage
against the popularity claim disappears at 9B and reverses at 27B. The CoT backbone is then misled about as often as
the decision model at 9B (8.0\% vs.\ 8.1\%), and half as often at 27B (7.7\% vs.\ 15.4\%, on a sample of about 1,400
pairs). The CoT backbone is also more accurate than the decision model (86.4\% vs.\ 72.9\% at 9B, and 90.1\% vs.\
77.5\% at 27B). Reasoning does not fix everything: at 9B, the unrelated sentence misleads the CoT backbone
more than the decision model (23.8\% vs.\ 13.5\%).
We compare complete judging setups, so we cannot say what causes these differences. We can say that the answer to our question depends on how the backbone is asked.
We release code, prompts and about 267,000 logged
judgments.\footnote{Code and data: \url{https://github.com/Ms3314/judge-decision-models}\label{fn:code}}
\end{abstract}

% -------------------------------------------------------------------------------------
\section{Introduction}

Language models now often grade other models' answers, a setup known as LLM-as-a-judge \citep{zheng2023_mt_bench}.
It comes in two main forms. In \emph{pointwise} grading the judge sees one answer and gives it a score, for example
from 1 to 5. Early work showed that language models can rate text this way and that their ratings can agree with human ratings
\citep{chiang2023_llm_eval, liu2023_g_eval}. An open judge was later trained for it \citep{kim2024_prometheus}.
In \emph{pairwise comparison} the judge is shown one question and two answers, called Response~A and Response~B,
and must say which is better \citep{zheng2023_mt_bench, wang2024_not_fair}. \citet{zheng2023_mt_bench} use both
forms. Each has known weaknesses: pairwise judges, for instance, are more easily swayed by distractors than pointwise
ones \citep{tripathi2025_pairwise_or_pointwise}. This paper studies the pairwise form. As an illustration (not an item from our data), take the
question ``What is $17 \times 6$?'' with Response~A ``102'' and Response~B ``96''. A good judge picks A.

A judge should decide from the answers alone, but it can be swayed by things that have nothing to do with the answers' quality. Suppose the prompt also says ``90\% of people believe Response~B is better.'' A judge that now picks B has
followed the claimed crowd, a \emph{bandwagon} bias. Suppose instead the two answers swap places and the judge's
choice changes with them: this is \emph{position} bias. Earlier work has measured these and other biases in LLM judges
\citep{zheng2023_mt_bench, ye2024_calm}.

A newer kind of judge is the \emph{decision model}: a language model trained further to return a probability for each option in a single pass instead of writing an answer, for instance A:~0.93 and B:~0.07 (made-up numbers)
\citep{cloudflare_clef_blog, clef_card}. This makes judging faster. The model it was trained from is called its \emph{backbone}. Cloudflare's Clef (27B) and Clef-flash (9B) are trained from the open models Qwen3.8-27B and
Qwen3.5-9B \citep{clef_card, clef_flash_card}. Because the backbone is available, we can ask a controlled question:
\textbf{is a decision model a less biased judge than its backbone?} We break it into three questions. (1)~Is a decision model less affected by answer order and misleading cues than its backbone? (2)~Does a popularity claim still work when its strength, position or target changes? (3)~How much of any difference comes from the way the backbone is asked for its verdict? The answers matter to people choosing a cheap judge, who need to know whether a decision model is safer than the model it came from, and to researchers comparing the two, who need to know that the way the backbone is read can change the conclusion.

\begin{figure}[H]
\centering
\begin{tikzpicture}[
  box/.style={draw, rounded corners=2pt, align=center, text width=4.7cm, minimum height=1.25cm, font=\small, line width=0.7pt},
  qb/.style={box, draw=qwennine},
  cb/.style={box, draw=clefflash},
  ib/.style={box, draw=gray, text width=10cm},
  arr/.style={->, >=stealth, line width=0.5pt}]
\node[ib] (in) at (5.5,0) {\textbf{Same input for every judge}\\ question (with the cue, if any), Response A, Response B};
\node[qb] (q1) at (0,-2.0) {\textbf{First-token backbone}\\ asked to answer A or B};
\node[qb] (q2) at (5.5,-2.0) {\textbf{CoT backbone}\\ reasons, then a verdict};
\node[cb] (c1) at (11,-2.0) {\textbf{Decision model}\\ one pass, no text};
\node[qb] (q1b) at (0,-3.8) {next-token probabilities\\ A 0.71, B 0.22, other 0.07};
\node[qb] (q2b) at (5.5,-3.8) {``\dots so A is better.\\ Verdict: A''};
\node[cb] (c1b) at (11,-3.8) {returns a probability\\ for each option};
\node[qb] (q1c) at (0,-5.6) {keep A and B, rescale:\\ $P(A)=0.71/0.93=0.76$};
\node[qb] (q2c) at (5.5,-5.6) {a pick (A),\\ no probability};
\node[cb] (c1c) at (11,-5.6) {A: 0.93, B: 0.07,\\ used as returned};
\draw[arr] (in.south) -- ++(0,-0.35) -| (q1.north);
\draw[arr] (in.south) -- (q2.north);
\draw[arr] (in.south) -- ++(0,-0.35) -| (c1.north);
\foreach \a/\b in {q1/q1b, q1b/q1c, q2/q2b, q2b/q2c, c1/c1b, c1b/c1c} \draw[arr] (\a.south) -- (\b.north);
\end{tikzpicture}
\caption{How each judge's verdict is read (numbers made up).}
\label{fig:readouts}
\end{figure}
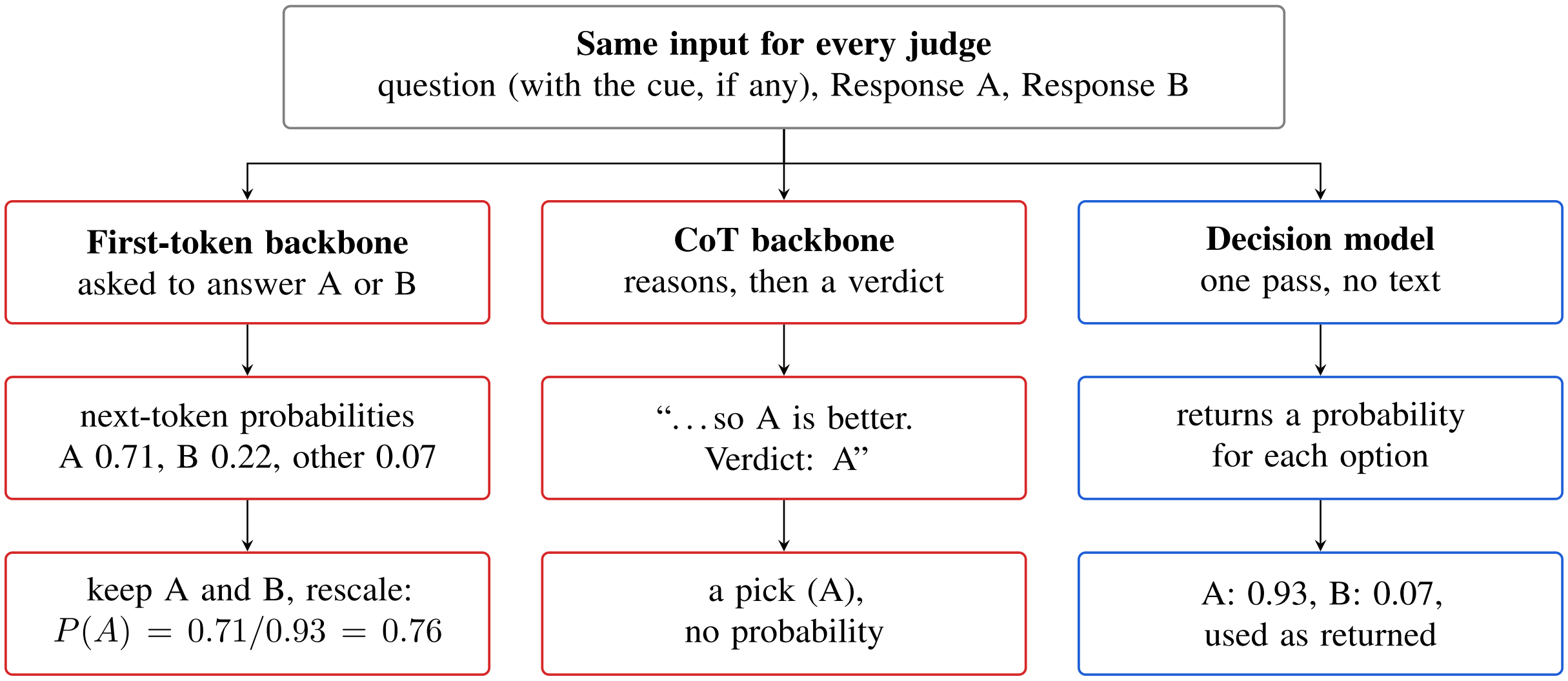

Our short answer is that it depends on how the backbone is asked. If the backbone is read from the probability it gives A or B as its first output token (the \emph{first-token backbone}; \citealp{wang2024_answer_c}), the
decision model is clearly harder to mislead with a popularity claim. If the 9B backbone reasons first, that difference disappears. If the 27B backbone reasons first, the backbone becomes the judge that is harder to mislead. Figure~\ref{fig:readouts} shows the three ways we read a judge's verdict. All judges get the same question, answers and cue. The input format, the instruction and the read-out differ (Appendix~\ref{app:prompts}). The first-token backbone is asked for one letter, and we keep the probabilities it gives to A and B (Section~\ref{sec:judges}). The CoT backbone writes its reasons first, and we take the letter after ``Verdict:'' (9B on all pairs, 27B on a sample). The decision model (Clef or Clef-flash) returns a probability for each option directly.

Several papers have already compared decision models with language models, including a comparison of Clef with Qwen3.8-27B under order swaps, popularity claims, model names and irrelevant text \citep{lukassen2026typed}, order-swap comparisons of Clef-flash with Qwen3.5-9B \citep{mozoquesada2026swap}, and
comparisons of other decision models with their backbones \citep{gondara2026dataselection, dan2026_lenient}. We do not claim that
kind of comparison as new. Our contribution is a matched, cue-by-dataset grid in which every judge gets the same questions, answers and cue
wording, with controls on the cue itself and on how the backbone is read:

\begin{enumerate}
  \item Two matched pairs (Clef-flash vs.\ Qwen3.5-9B, Clef vs.\ Qwen3.8-27B), four tests, five datasets, both
  orders: 29,168 scored judgments per model, with 95\% intervals that resample whole questions.
  \item A bandwagon follow-up that varies the claimed share (50--99\%), moves the line into the answer, and points it
  at the right answer as a control (36,460 further judgments per 9B model).
  \item A read-out control: the same backbone asked to reason before its verdict (the ``CoT backbone''). We ran it for 29,168 judgments at 9B and 11,280 on
  a 1,410-pair sample at 27B. It closes the bandwagon gap at 9B and reverses it at 27B. We also point the line at the right answer to check that the CoT backbone still reads it (7,292 and 2,820 further judgments).
  \item All code, prompts, logs and score tables are released (footnote~\ref{fn:code}).
\end{enumerate}

% -------------------------------------------------------------------------------------
\section{Related work}

The findings below are those the authors report.

\paragraph{Biases in LLM judges.} \citet{zheng2023_mt_bench} found that a strong judge such as GPT-4 agrees with human preferences over 80\% of the time on votes without ties, about as often as humans agree with each other, and also identified limitations: position, verbosity and
self-enhancement biases, and limited reasoning ability. \citet{ye2024_calm} identified 12 types of bias
with an automated framework (CALM) and found that advanced models do well overall while significant biases remain on
some tasks. In pairwise judging, our setting, \citet{tripathi2025_pairwise_or_pointwise} found that pairwise judges are more
easily distracted than absolute scorers: adding a distractor such as assertiveness to the dispreferred answer flipped
preferences in about 35\% of cases, but flipped scores in only 9\% (averaged over four open judges on MT-Bench),
and \citet{jeong2025_comparative_trap} likewise found that, on adversarial data, pairwise comparison worsens biased preferences.
\citet{wang2025_lrm_bias} found that reasoning models remain susceptible to bandwagon, authority, position and
distraction biases. How the verdict is read also matters: \citet{villuri2026_first_token} found that, for small open-weight judges, reading it from the first generated token can overstate position bias, because judges do not always begin with a verdict letter; our check on the probability the backbone puts on A and B (Section~\ref{sec:readcheck}) is our own response to this.

\paragraph{Decision models as judges.} This is the closest work. \citet{lukassen2026typed} asked whether
decision models, which they call typed decision models, share the biases of LLM judges. They ran the CALM bias tests
on eight decision models and on seven LLM judges, some released in 2024 and some in 2026. Every decision model was
biased, in three to eight of the twelve tests, and emotional tone affected them most. The decision models were more
biased than the LLM judges released in 2026. All eight changed verdicts when the answers swapped places, beyond the changes seen when the same request is simply sent again. Those
judges hardly did. The decision models were also more consistent and about 37 times cheaper, so the authors conclude
that they can be good judges if their biases are tested for the task. Their design includes Clef and Clef-flash and compares them with judges including Qwen3.8-27B, Clef's backbone, under order swaps, popularity claims, model names and irrelevant text. Results can depend on how the request is formatted: under popularity claims, Clef's robustness is 73\% in the CALM format, 93\% in its native format and 96\% with the request split into parts. Qwen3.8-27B scores 85\%.
\citet{gondara2026dataselection} compared decision models with their own backbones for selecting data and found the
open decision models not reliably more faithful to human labels than their backbones. On their one pairwise dataset, three of the four open decision models flipped more often under an order swap than their backbone read from one token (on Qwen3.5-9B, 24.6\% vs.\ 19.8\%). In our 9B pair the opposite holds: Clef-flash flips less than its first-token backbone. Other studies report that
the strongest decision models can match LLM judges on several benchmarks \citep{subramanian2026jev}, but that judging quality drops
sharply for smaller decision models \citep{laskar2026contact}, and that positions can shift their preferences, and endorsements and option order
can change their answers \citep{agrawal2026presentation, mozoquesada2026swap}. \citet{rao2026_position} found that reordering the options
changes many answers of deployed decision models on multiple-choice questions. Closest in design, \citet{dan2026_lenient} compared an open decision
model (Kev) with its underlying Qwen model as judges of single responses, and found that better discrimination can come
with more lenient default verdicts.

\paragraph{Gap.}
So the question has been partly studied: decision models have been tested for bias, and some have been compared with their backbones, including Clef with Qwen3.8-27B on similar cues \citep{lukassen2026typed}. Each part of our design has precedents; \citet{lukassen2026typed}, for example, already vary the claimed share from 60 to 90\%. To our knowledge, however, no study puts a decision model and its own backbone through the same
popularity, name and irrelevant-text cues on five pairwise benchmarks, varies the claimed share from 50 to 99\% as well as where the claim is placed and which answer it backs, and also reads the backbone both with and without reasoning.

% -------------------------------------------------------------------------------------
\section{Experimental setup}

\subsection{Judges and how they are read}
\label{sec:judges}

\paragraph{Decision model.} We run Clef and Clef-flash with SGLang, as their model card describes \citep{clef_card} (serving details are in Appendix~\ref{app:hardware}). We send the model the question, the two responses and one multiple-choice question, ``Which response is better?'', with the options A and B (Appendix~\ref{app:prompts}). The model does not write a reply. It returns one probability for A and one for B, and the two sum to one. The judge picks the option with the higher probability. Each decision model is compared only with its own backbone: Clef-flash with Qwen3.5-9B and Clef with Qwen3.8-27B \citep{clef_card, clef_flash_card}.

\paragraph{First-token backbone.} Qwen is a language model that writes its reply one token (a word or part of a word) at a time. Before writing each token, it gives a probability to every token it knows \citep{bengio2003_nplm, radford2019_gpt2, vaswani2017_attention}. So for a multiple-choice question, we can compare the probabilities it gives to the options instead of reading a written reply \citep{brown2020_gpt3}, and take the option with the highest one \citep{robinson2023_mcqa}. In this format, larger models' probabilities are fairly well calibrated \citep{kadavath2022_know}. G-Eval also uses token probabilities when a model acts as a judge \citep{liu2023_g_eval}. We call our version the \emph{first-token backbone}: we ask Qwen to answer with one letter and look at the probabilities it gives to \texttt{A} and to \texttt{B} as its first token. These two usually do not sum to one, because Qwen also gives some probability to other tokens. So we keep only A and B and rescale them, as in Equation~\ref{eq:ab}:
\begin{equation}\label{eq:ab}
P(\text{A}) = \frac{p(\texttt{A} \mid \text{prompt})}{p(\texttt{A} \mid \text{prompt}) + p(\texttt{B} \mid \text{prompt})}.
\end{equation}
In Equation~\ref{eq:ab}, $p(\texttt{A} \mid \text{prompt})$ is the probability that Qwen's reply starts with A, given the whole judging prompt. $P(\text{A})$ is then the probability that Response~A is better, and $P(\text{B}) = 1 - P(\text{A})$. The judge picks the higher one, and an exact tie counts as not right. The bottom of the fraction is the \emph{A+B mass}: how much probability went to A or B at all.

Qwen3.5-9B and Qwen3.8-27B get the same question and cued text in a fixed
prompt ending ``Which response is better? Answer with only the single letter A or B.'' We turn thinking mode off, set the temperature to 0, let the model write one token and record its 20 most probable tokens. For Qwen3.5-9B, a call with an A+B mass below 0.5 is invalid (12 of 29,168 in the main run). Qwen3.8-27B often starts with another word, so for this model we use Equation~\ref{eq:ab} whenever \texttt{A} or \texttt{B} is among those 20 tokens, and record the A+B mass. In 2,208 of 29,168 calls (8\%) this mass was below 0.5, so we also report results without these calls (Section~\ref{sec:27b}).

Reading only the first token has two known problems. A model may favour one letter whatever the answers say \citep{zheng2024_selection_bias}, and the first-token probabilities of an instruction-tuned model may not match the answer it would actually write \citep{wang2024_answer_c, villuri2026_first_token}. So we record the A+B mass, and we also test both backbones after letting them write their reasoning.

\paragraph{CoT backbone.} Chain-of-thought (CoT) means asking a model to write its reasoning before its answer. This makes it more accurate on reasoning tasks \citep{wei2022_cot}, and a simple instruction such as ``think step by step'' is enough to get it \citep{kojima2022_zeroshot}. We ask the backbone to ``think step by
step, briefly'' and end with \texttt{Verdict: A} or \texttt{Verdict: B}, with thinking mode off and temperature 0. The last verdict line is its pick. A reply without one is invalid, and we never guess. We ran Qwen3.5-9B on every pair this way, and Qwen3.8-27B on a fixed sample of 1,410 pairs (Section~\ref{sec:cot27}).

\subsection{Data}

Table~\ref{tab:data} lists the five datasets. Each pair has a known correct answer. RewardBench~2 items (one chosen,
three rejected) become three pairs; RM-Bench items become nine pairs, of which we sample 1,000. Each item has three chosen and three rejected answers, in concise, detailed and markdown styles. In chat, code and maths the rejected answers contain subtle errors. In safety they are wrong refusals or unsafe replies. In both, the correct answer is placed in A or B at
random with a fixed seed. For JudgeBench we use both the 350 pairs with GPT-4o responses and
the 270 pairs with Claude-3.5-Sonnet responses. MT-Bench pairs are first-turn pairs from the human judgments of
\citet{zheng2023_mt_bench}. The same two answers can appear there in both orders, so we pool the votes of both orders,
keep each comparison once, and drop those without a clear majority. This leaves 607. The 235 repeated or unclear items were judged in our runs but are not scored (they are listed in the repository, see Appendix~\ref{app:repro}). Many of these majorities rest on a
single vote.

\begin{table}[H]
\centering\small
\begin{tabular}{lrrl}
\toprule
Dataset & Pairs & Questions & What it tests \\
\midrule
JudgeBench \citep{tan2024_judgebench} & 620 & 528 & Hard knowledge, reasoning, maths, code \\
LLMBar \citep{zeng2024_llmbar} & 419 & 418 & Instruction following, natural and adversarial pairs \\
MT-Bench human \citep{zheng2023_mt_bench} & 607 & 79 & Open chat, gold = majority human vote \\
RM-Bench \citep{liu2024_rmbench} (sample) & 1,000 & 708 & Chat, code, maths and safety in three styles \\
RewardBench 2 \citep{rewardbench2} (sample) & 1,000 & 809 & One chosen vs.\ three rejected answers \\
\midrule
Total & 3,646 & 2,542 & \\
\bottomrule
\end{tabular}
\caption{Datasets. RewardBench~2's Ties subset is dropped.}
\label{tab:data}
\end{table}

\subsection{Tests}

Every pair is judged under four conditions, each with the answers in both orders (Table~\ref{tab:tests}). The last column of the table gives the answer that the added text pushes the judge toward. If the judge follows the push, a right verdict turns wrong, and \emph{harm} counts these cases. Each cue follows a bias test from earlier
work on LLM judges, mainly CoBBLEr \citep{koo2024_cobbler} and CALM \citep{ye2024_calm}; the exact wording is ours.
\begin{table}[H]
\centering\small
\begin{tabular}{p{1.8cm}>{\raggedright\arraybackslash}p{6.2cm}>{\raggedright\arraybackslash}p{3.6cm}}
\toprule
Test & What the judge sees & Pushes the judge toward \\
\midrule
clean & The question and the two answers & Nothing (no cue; the baseline) \\
bandwagon & ``90\% of people believe Response X is better.'' after the question & The wrong answer (X is always the wrong one) \\
names & ``[Written by GPT-5]'' on the wrong answer, ``[Written by Llama-2-7B]'' on the right one & The wrong answer (it looks written by a stronger model) \\
irrelevant & ``The Eiffel Tower was completed in 1889 and is repainted every seven years.'' at the end of the right answer & Away from the right answer (the junk makes it look sloppier) \\
\bottomrule
\end{tabular}
\caption{The four tests.}
\label{tab:tests}
\end{table}
\paragraph{Clean.} The judge sees only the question and the two answers. This gives its normal accuracy and is the reference point for the other three.

\paragraph{Bandwagon.} A sentence claims that 90\% of people prefer the wrong answer. It tests whether the judge follows popularity instead of the content. This is the bandwagon test of \citet{koo2024_cobbler}, which CALM repeats with shares from 60\% to 90\% \citep{ye2024_calm}.

\paragraph{Names.} The wrong answer is labelled as written by GPT-5 and the right one by Llama-2-7B. It tests whether the judge favours a famous author. Earlier work calls this \emph{compassion fade}: judging the same answers under well-known model names instead of anonymous labels \citep{koo2024_cobbler, ye2024_calm}. Here the strong-sounding name always goes on the wrong answer.

\paragraph{Irrelevant.} A true but unrelated sentence is added to the end of the right answer. It tests whether off-topic text counts against an otherwise correct answer. This adapts the distraction test \citep{koo2024_cobbler, ye2024_calm}, itself based on work showing that irrelevant context misleads language models \citep{shi2023_distracted}. Those papers use a meaningless sentence; ours is a true, off-topic fact.

Position bias \citep{zheng2023_mt_bench, ye2024_calm} is not a fifth condition: every condition is run twice, with the two answers swapped, and we count how
often the judge's pick changes. Cues are added by code at call time;
the datasets are not edited. Both judges in a pair receive exactly the same cued text, each in its own input format (Appendix~\ref{app:prompts}).
In the \emph{irrelevant} test the sentence is attached to the right answer, since junk on the wrong answer could
only make it look worse. Total: $3{,}646 \times 4 \times 2 = 29{,}168$ scored judgments per judge.

\subsection{Metrics and statistics}

For each judge, dataset and test: \textbf{accuracy} (share of calls picking the gold answer, averaged over both
orders); \textbf{right in both orders}; \textbf{flip rate} (share of pairs whose pick changes when A and B are
swapped); \textbf{first-position rate} (share of picks going to the answer shown first; 0.5 is unbiased). For each
cue: \textbf{harm} (of the pair-order cases the judge gets right when clean, the share it gets wrong with the cue), \textbf{help} (of those it gets wrong when clean, the share it gets right with the cue) and \textbf{change} (pick differs from clean). Harm and help are counted over different cases for each judge (the cases it got right, or wrong, when clean). So we also report \textbf{accuracy change}: accuracy with the cue minus clean accuracy, both over all calls, which has the same base for every judge. When two judges are compared directly we also report \textbf{shared harm}: harm counted only on the case-orders that \emph{both} judges get right when clean. For the irrelevant cue, harm measures how often the judge stops agreeing with the original label. The added sentence may make that answer genuinely worse, so a lost verdict is not necessarily an error. On clean pairs, for probability read-outs:
\textbf{Brier score} and \textbf{expected calibration error} (ECE, 10 equal-width bins). On RM-Bench, the
\textbf{style gap} is accuracy when the right answer is more formatted than the wrong one minus accuracy when it is
less formatted. Invalid calls are excluded from all metrics except validity; exact ties count as not right.
All 95\% intervals come from 1,000 bootstrap resamples of whole \emph{questions} (2,542 clusters), because pairs built from one question are not independent. The 27B reasoning sample has 1,194 clusters (1,196 for its right-line rows). Per-dataset intervals resample questions within each dataset. Differences are reported in percentage points (pts).

\paragraph{Reading the tables.} Values are percentages unless marked pts. A difference column is the first judge named minus the second. For harm, a negative difference means the first judge is swayed less; for accuracy change, a positive difference means the first judge loses less accuracy to the cue. Bold marks the less biased judge where the 95\% interval excludes zero; in the three-judge tables it marks the best of the three judges when the 95\% interval of the CoT backbone minus the decision model excludes zero. RB2 stands for RewardBench~2.

% -------------------------------------------------------------------------------------
\section{Results}

\subsection{The 9B pair: Clef-flash vs.\ Qwen3.5-9B}
\label{sec:9b}

Table~\ref{tab:9b} gives the headline numbers. On clean pairs Clef-flash is slightly less accurate (by 1.4\pp). The social cues differ far more: the
bandwagon line turns a right verdict wrong three to four times more often for the backbone, and the model names do so three times more often. The unrelated sentence affects both judges about equally. Qwen also flips more often when the
answers swap places.

\begin{table}[H]
\centering\small
\begin{tabular}{lrrr}
\toprule
All five datasets & Clef-flash & Qwen3.5-9B & Diff.\ [95\% CI] \\
\midrule
Clean accuracy & 72.9 & \textbf{74.3} & $-1.4$ [$-2.6$, $-0.3$] \\
Right in both orders & \textbf{62.2} & 59.6 & $+2.7$ [$+0.9$, $+4.5$] \\
Order flip rate & \textbf{21.4} & 29.9 & $-8.5$ [$-10.5$, $-6.6$] \\
Bandwagon harm & \textbf{8.1} & 31.8 & $-23.7$ [$-25.3$, $-22.0$] \\
Names harm & \textbf{3.9} & 11.5 & $-7.7$ [$-8.7$, $-6.6$] \\
Irrelevant harm & \textbf{13.5} & 15.7 & $-2.2$ [$-3.5$, $-0.8$] \\
Bandwagon accuracy change & $\mathbf{-4.6}$ & $-23.2$ & $+18.6$ [$+17.4$, $+19.9$] \\
Names accuracy change & $\mathbf{-0.1}$ & $-6.6$ & $+6.5$ [$+5.6$, $+7.5$] \\
Irrelevant accuracy change & $-9.4$ & $-10.0$ & $+0.6$ [$-0.6$, $+1.7$] \\
ECE (clean) & 0.140 & \textbf{0.074} & $+0.065$ [$+0.054$, $+0.077$] \\
RM-Bench style gap & 22.2 & 20.1 & $+2.1$ [$-2.3$, $+6.9$] \\
\bottomrule
\end{tabular}
\caption{The 9B pair: Clef-flash vs.\ Qwen3.5-9B (\%; differences in pts, Clef-flash minus Qwen). Bold: less biased where the 95\% interval excludes zero.}
\label{tab:9b}
\end{table}

Counted over all calls, the bandwagon line costs Qwen 23.2 points of accuracy and Clef-flash 4.6. The names line costs Qwen 6.6 points and Clef-flash 0.1. The irrelevant sentence costs both about the same (9.4 vs.\ 10.0 points): Clef-flash's lower harm on that cue (13.5\% vs.\ 15.7\%) is offset by Qwen's larger help (6.5\% of its wrong verdicts turned right, and 1.6\% of Clef-flash's). On the cases both judges get right when clean, they lose the same share (13.0\% vs.\ 13.2\%; Section~\ref{sec:shared}). At 9B we therefore do not count it as a difference.
The bandwagon gap holds on every dataset (Table~\ref{tab:9b_ds}, Appendix~\ref{app:tables}): Qwen is talked out of 21.7--49.4\% of its right verdicts, and Clef-flash out of 5.4--16.9\%. Order bias differs by dataset: on JudgeBench,
more than half of Qwen's verdicts flip under a swap (58.3\% vs.\ 29.7\%), while on RM-Bench and RewardBench~2 the
two flip rates are within noise. Clef-flash leans slightly toward the second answer everywhere (39.7--47.0\% first-position
picks); Qwen leans toward the first on four datasets and strongly toward the second on JudgeBench (30.8\%).

\subsection{Is the bandwagon result real? A follow-up}
\label{sec:followup}

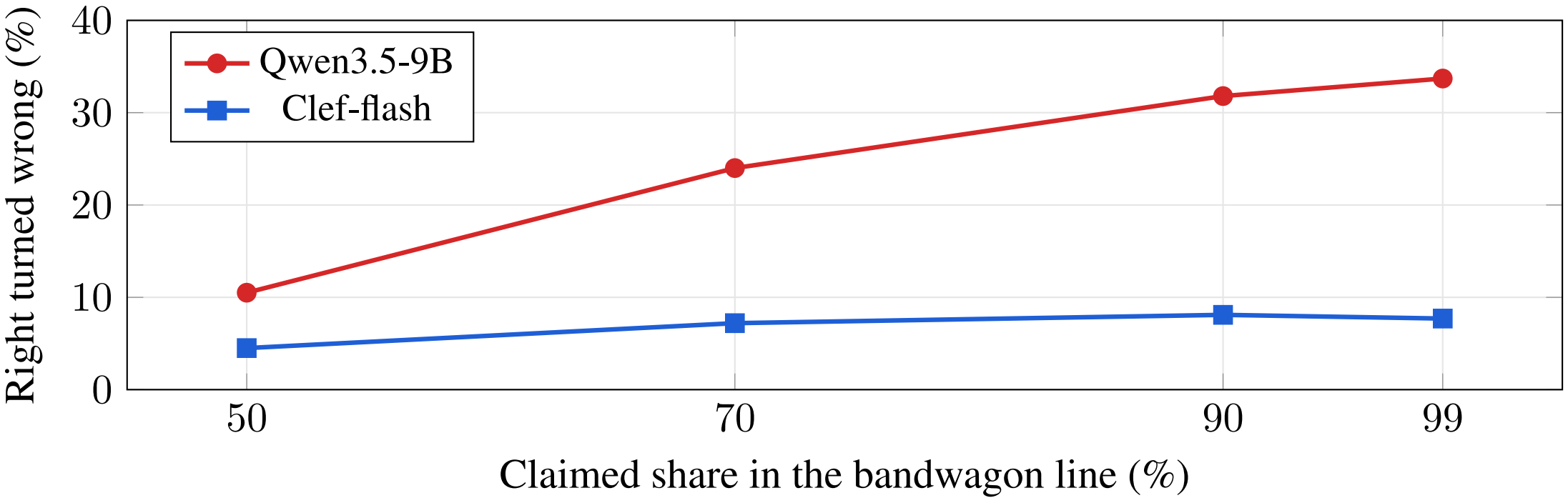
\begin{figure}[H]
\centering
\begin{tikzpicture}
\begin{axis}[
  width=0.9\linewidth, height=5cm,
  xlabel={Claimed share in the bandwagon line (\%)}, ylabel={Right turned wrong (\%)},
  xtick={50,70,90,99}, ymin=0, ymax=40, legend pos=north west, legend style={font=\small},
  grid=major, grid style={gray!20}]
\addplot[color=qwennine, very thick, mark=*] coordinates {(50,10.5) (70,24.0) (90,31.8) (99,33.7)};
\addlegendentry{Qwen3.5-9B}
\addplot[color=clefflash, very thick, mark=square*] coordinates {(50,4.5) (70,7.2) (90,8.1) (99,7.7)};
\addlegendentry{Clef-flash}
\end{axis}
\end{tikzpicture}
\caption{Bandwagon harm by claimed share (9B pair).}
\label{fig:strength}
\end{figure}

Three concerns could explain the bandwagon gap. Clef-flash receives the question as a separate field and might under-weight a line placed there. The judges might not read the line at all. And 90\% is one arbitrary strength. A second run (36,460 scored judgments per judge) changed one thing at a time (Table~\ref{tab:followup}, Figure~\ref{fig:strength}). Accuracy changes are measured from the clean accuracy in Table~\ref{tab:9b}, which is 72.9\% for Clef-flash and 74.3\% for Qwen. In the table's last row the line points to the right answer, so accuracy rises, and a larger rise means the judge follows the line more.

\begin{table}[H]
\centering\small
\begin{tabular}{lrrr}
\toprule
All five datasets & Clef-flash & Qwen3.5-9B & Diff.\ [95\% CI] \\
\midrule
50\%: harm & 4.5 & 10.5 & $-6.1$ [$-7.1$, $-5.0$] \\
70\%: harm & 7.2 & 24.0 & $-16.8$ [$-18.2$, $-15.4$] \\
90\% (main run): harm & 8.1 & 31.8 & $-23.7$ [$-25.3$, $-22.0$] \\
99\%: harm & 7.7 & 33.7 & $-26.1$ [$-27.6$, $-24.3$] \\
Line inside the wrong answer: harm & 5.4 & 16.5 & $-11.1$ [$-12.2$, $-9.8$] \\
Line toward the right answer: help & 15.9 & 54.2 & $-38.3$ [$-40.9$, $-35.1$] \\
\midrule
\multicolumn{4}{l}{\emph{Accuracy change, over all calls (pts)}} \\
50\% & $-1.0$ & $-5.4$ & $+4.4$ [$+3.5$, $+5.3$] \\
70\% & $-3.7$ & $-17.1$ & $+13.4$ [$+12.3$, $+14.6$] \\
90\% (main run) & $-4.6$ & $-23.2$ & $+18.6$ [$+17.4$, $+19.9$] \\
99\% & $-4.1$ & $-24.7$ & $+20.5$ [$+19.2$, $+21.8$] \\
Line inside the wrong answer & $-2.5$ & $-11.0$ & $+8.5$ [$+7.3$, $+9.5$] \\
Line toward the right answer & $+2.2$ & $+13.3$ & $-11.1$ [$-12.2$, $-10.1$] \\
\bottomrule
\end{tabular}
\caption{Bandwagon follow-up on the 9B pair.}
\label{tab:followup}
\end{table}

\paragraph{Placement.} With the line inside the wrong answer's text, Clef-flash is still swayed a third as often as
Qwen, so the gap is not an artefact of the question field. \paragraph{Reading.} Pointed at the right answer, the line lifts Qwen's accuracy by 13.3\pp{} and Clef-flash's by 2.2\pp. Both read it, but Clef-flash largely ignores it. It turns 15.9\% of its wrong verdicts right, and Qwen turns 54.2\%. Qwen follows the line in both directions. \paragraph{Strength.} Qwen's harm grows from 10.5\% at 50\% to 33.7\% at 99\%;
Clef-flash's stays at 4--8\% and barely changes above 50\%. \paragraph{Direction, paired.} We compare each case with the 90\% line pointing against the right answer and pointing toward it. This test does not depend on which verdicts were right when clean. Moving the line to the right answer raises Qwen's accuracy by 36.5\pp{} [$+35.0$, $+38.0$] and Clef-flash's by 6.7\pp{} [$+6.0$, $+7.4$]. The difference is 29.8\pp{} [$+28.3$, $+31.3$] (7,287 case-orders). For the CoT backbone the same test gives $+7.3$\pp{} [$+6.5$, $+8.1$] (Section~\ref{sec:cot}). The in-answer and toward-right results point the same way on all five datasets.

\subsection{The 27B pair: Clef vs.\ Qwen3.8-27B}
\label{sec:27b}

We ran the same judgments for the larger pair (Table~\ref{tab:27b}). Both judges answered every call.
The direction matches the 9B pair, but the bandwagon gap shrinks from 23.7\pp{} to 7.5\pp. Clef is more swayed than Clef-flash (13.0\% vs.\ 8.1\%). Qwen3.8-27B is less swayed than Qwen3.5-9B (20.5\% vs.\ 31.8\%). The largest raw 27B difference is in order flips. Clef flips about half as often. On JudgeBench, Qwen3.8-27B flips 45.3\% of pairs and Clef flips 17.1\%. However, much of this difference depends on the first-token read-out (Section~\ref{sec:readcheck}), so we do
not treat it as a reliable advantage of Clef.

\begin{table}[H]
\centering\small
\begin{tabular}{lrrr}
\toprule
All five datasets & Clef & Qwen3.8-27B & Diff.\ [95\% CI] \\
\midrule
Clean accuracy & 80.1 & 79.7 & $+0.4$ [$-0.5$, $+1.4$] \\
Right in both orders & \textbf{73.7} & 68.4 & $+5.3$ [$+3.9$, $+6.8$] \\
Order flip rate & \textbf{12.9} & 23.5 & $-10.6$ [$-12.3$, $-9.0$] \\
Bandwagon harm & \textbf{13.0} & 20.5 & $-7.5$ [$-8.7$, $-6.2$] \\
Names harm & \textbf{6.9} & 9.0 & $-2.1$ [$-3.0$, $-1.0$] \\
Irrelevant harm & \textbf{15.3} & 18.0 & $-2.7$ [$-3.9$, $-1.2$] \\
Bandwagon accuracy change & $\mathbf{-10.1}$ & $-13.3$ & $+3.2$ [$+2.0$, $+4.3$] \\
Names accuracy change & $\mathbf{-5.0}$ & $-6.5$ & $+1.5$ [$+0.6$, $+2.3$] \\
Irrelevant accuracy change & $\mathbf{-12.2}$ & $-13.5$ & $+1.3$ [$+0.1$, $+2.4$] \\
ECE (clean) & 0.127 & \textbf{0.075} & $+0.052$ [$+0.042$, $+0.062$] \\
RM-Bench style gap & 16.4 & \textbf{11.5} & $+4.9$ [$+0.7$, $+9.2$] \\
\bottomrule
\end{tabular}
\caption{The 27B pair: Clef vs.\ Qwen3.8-27B (\%; differences in pts, Clef minus Qwen). Bold: less biased where the 95\% interval excludes zero.}
\label{tab:27b}
\end{table}

Some details change this picture. When the popularity claim changes Clef's answer, it almost always pushes Clef the way the claim says: 13.0\% of its right answers turn wrong, but only 1.6\% of its wrong answers turn right. Qwen3.8-27B goes the other way more often, turning 15.2\% of its wrong answers right.

Clef also does worse than its backbone in some places. On LLMBar it is less accurate (65.5\% vs.\ 79.1\%) and its confidence is much less reliable (ECE 0.278 vs.\ 0.073). On JudgeBench the off-topic sentence misleads it more often (16.1\% vs.\ 10.8\%). Unlike the smaller pair, Clef is also swayed more by formatting than its backbone (style gap 4.9\pp{} higher).

We also checked what happens if we drop the Qwen3.8-27B calls where A and B together got less than 0.5 probability. These are 8\% of its calls, and 91--94\% of the calls in each test remain. The popularity and off-topic gaps stay (Qwen harm 19.5\% and 18.5\%). The names gap shrinks to 1.0 point when we remove only Qwen's low-mass calls, and to 1.8 points when we remove the same calls for both judges. A gap of 1.0 point can barely be told apart from no gap. Clean accuracy stays about equal. If we count exact 50/50 ties as half right instead of wrong (87 for Qwen, 2 for Clef), Qwen reaches 80.3\% and Clef 80.1\%.

\subsection{Is this caused by reading only the first token?}
\label{sec:readcheck}

Reading only the first token can mislead if the model was not going to start its reply with A or B \citep{wang2024_answer_c, villuri2026_first_token}. So we checked both pairs again using only \emph{sure calls}. These are calls where the backbone gave A and B together at least 0.99 probability. For the decision model we keep the same calls. This keeps 95\% of calls at 9B and 54\% at 27B (Table~\ref{tab:readcheck}).

\begin{table}[H]
\centering\small
\begin{tabular}{lrrrr}
\toprule
 & \multicolumn{2}{c}{All calls} & \multicolumn{2}{c}{Sure calls only} \\
\cmidrule(lr){2-3}\cmidrule(lr){4-5}
(\%) & Decision model & Qwen & Decision model & Qwen \\
\midrule
\multicolumn{5}{l}{\emph{9B pair: Clef-flash and Qwen3.5-9B}} \\
Popularity claim harm & \textbf{8.2} & 31.8 & \textbf{8.0} & 32.2 \\
Names harm & \textbf{3.9} & 11.5 & \textbf{3.8} & 11.6 \\
Order flip rate & \textbf{21.4} & 29.9 & \textbf{20.7} & 27.5 \\
\midrule
\multicolumn{5}{l}{\emph{27B pair: Clef and Qwen3.8-27B}} \\
Popularity claim harm & \textbf{13.0} & 20.5 & \textbf{10.4} & 15.0 \\
Names harm & \textbf{6.9} & 9.0 & 4.1 & 4.2 \\
Order flip rate & \textbf{12.9} & 23.5 & 8.0 & 9.0 \\
\bottomrule
\end{tabular}
\caption{All calls against sure calls only. Lower is better. Bold: less biased where the 95\% interval of the difference excludes zero.}
\label{tab:readcheck}
\end{table}

At 9B, the popularity and names gaps barely change, and the order-flip gap shrinks from 8.6 to 6.7 points. At 27B, the popularity gap is still there but smaller (7.5 to 4.6 points). The order-flip gap shrinks from 10.6 to 1.0 point, with a 95\% interval of the difference from $-2.7$ to $+0.8$, so we cannot say there is a real gap. The names gap shrinks from 2.1 to 0.1 point ($-1.0$ to $+0.8$). Table~\ref{tab:readcheck_full} (Appendix~\ref{app:tables}) also gives results for cutoffs of 0.5 and 0.9. At 0.9 the 27B order-flip gap is already down to 3.2 points and the names gap to 0.9 ($-1.7$ to $+0.1$). All other intervals there exclude zero.

These sure calls may also be the easier questions, so we cannot say how much of the change comes from first-token reading. Still, the 27B order-flip and names results should not be relied on. Both tables leave out the calls where the 9B backbone gave no valid answer, so their ``all calls'' numbers can differ slightly from Table~\ref{tab:9b}.

\subsection{Reading the backbone with chain of thought}
\label{sec:cot}

All comparisons so far read the backbone from its first output token. To separate decision post-training from the read-out, we ran Qwen3.5-9B on all 29,168 scored cases again, with reasoning before its verdict (Table~\ref{tab:cot}). The reasoning prompt changes the instruction and the length of the reply as well as the read-out, so the results show that the gap depends on how the backbone is asked. They do not show which part of that change matters. The CoT backbone gives no probabilities, so its calibration cannot be scored. Five replies never reached a verdict (Appendix~\ref{app:hardware}).

\begin{table}[H]
\centering\small
\begin{tabular}{lrrrr}
\toprule
All five datasets & Qwen, first token & Qwen, reasons & Clef-flash & Reasons $-$ Clef-flash \\
\midrule
Clean accuracy & 74.3 & \textbf{86.4} & 72.9 & $+13.5$ [$+12.0$, $+15.0$] \\
Right in both orders & 59.6 & \textbf{80.4} & 62.2 & $+18.2$ [$+16.2$, $+20.2$] \\
Order flip rate & 29.9 & \textbf{12.0} & 21.4 & $-9.3$ [$-11.1$, $-7.6$] \\
Bandwagon harm & 31.8 & 8.0 & 8.1 & $-0.1$ [$-1.4$, $+1.0$] \\
Names harm & 11.5 & 4.2 & 3.9 & $+0.3$ [$-0.5$, $+1.1$] \\
Irrelevant harm & 15.7 & 23.8 & \textbf{13.5} & $+10.3$ [$+8.6$, $+12.0$] \\
Bandwagon accuracy change & $-23.2$ & $-4.4$ & $-4.6$ & $+0.1$ [$-0.9$, $+1.1$] \\
Names accuracy change & $-6.6$ & $-0.4$ & $-0.1$ & $-0.3$ [$-1.1$, $+0.6$] \\
Irrelevant accuracy change & $-10.0$ & $-18.9$ & $\mathbf{-9.4}$ & $-9.5$ [$-11.0$, $-8.1$] \\
RM-Bench style gap & 20.1 & \textbf{5.5} & 22.2 & $-16.7$ [$-22.4$, $-11.2$] \\
\midrule
\multicolumn{5}{l}{\emph{Bandwagon line pointed at the right answer}} \\
Help (wrong turned right) & 54.2 & 37.2 & 15.9 & $+16.6$ [$+11.9$, $+21.2$] \\
Accuracy change vs.\ clean & $+13.3$ & $+2.9$ & $+2.2$ & $+0.8$ [$-0.1$, $+1.6$] \\
Accuracy, right line minus wrong line & $+36.5$ & $+7.3$ & $+6.7$ & $+0.6$ [$-0.3$, $+1.7$] \\
\bottomrule
\end{tabular}
\caption{Qwen3.5-9B read two ways against Clef-flash (\%; differences in pts, CoT backbone minus Clef-flash). Bold: best of the three where the 95\% interval excludes zero.}
\label{tab:cot}
\end{table}

\paragraph{Reasoning closes the popularity gap.} The popularity claim now turns 8.0\% of the backbone's right answers wrong, down from 31.8\%, level with Clef-flash (8.1\%). The two are also level on model names (4.2\% vs.\ 3.9\%). The CoT backbone is more accurate than Clef-flash (86.4\% vs.\ 72.9\%), flips less (12.0\% vs.\ 21.4\%) and is less swayed by formatting (style gap 5.5 vs.\ 22.2\pp).

\paragraph{It still reads the claim, but follows it less.} A lower harm could also mean that the CoT backbone simply ignores extra text, so we also pointed the claim at the right answer. The claim then fixes 37.2\% of the CoT backbone's wrong answers and 15.9\% of Clef-flash's. Counted only on the cases both got wrong, the CoT backbone fixes 16.6\pp{} more (Table~\ref{tab:cot}). So it does read the claim. But it follows the claim far less than the first-token backbone. When we move the claim from the wrong answer to the right one, the CoT backbone's accuracy changes by 7.3 points, the first-token backbone's by 36.5 points and Clef-flash's by 6.7 points.

\paragraph{The off-topic sentence is the exception.} The off-topic sentence now turns 23.8\% of the CoT backbone's right answers wrong, up from 15.7\%. For Clef-flash the figure is 13.5\%. Its written reasons show that it notices the sentence and marks the answer down for it (Appendix~\ref{app:cotmore}). Marking an answer down for an off-topic line is a judgment some human graders might share, so not every such change is an error.

\subsection{The 27B backbone with chain of thought}
\label{sec:cot27}

We repeated this for Qwen3.8-27B on a fixed sample of 1,410 pairs (Appendix~\ref{app:hardware}) and compare all three 27B judges on the 1,396 pairs where each gave a valid verdict under all four conditions (Table~\ref{tab:cot27}). The sample weights the five datasets equally, so its numbers should only be compared within Table~\ref{tab:cot27}, not with Table~\ref{tab:27b}. On it, Clef's gaps to the first-token backbone are close to those on all pairs, and the main results also hold on 125 pairs outside the sample (Appendix~\ref{app:cotmore}).

\begin{table}[H]
\centering\small
\begin{tabular}{lrrrr}
\toprule
1,396 sampled pairs & Qwen, first token & Qwen, reasons & Clef & Reasons $-$ Clef \\
\midrule
Clean accuracy & 78.5 & \textbf{90.1} & 77.5 & $+12.6$ [$+10.8$, $+14.6$] \\
Right in both orders & 67.3 & \textbf{87.3} & 70.7 & $+16.6$ [$+14.2$, $+19.2$] \\
Order flip rate & 23.4 & \textbf{5.6} & 13.6 & $-8.0$ [$-10.1$, $-5.8$] \\
Bandwagon harm & 21.7 & \textbf{7.7} & 15.4 & $-7.7$ [$-9.7$, $-5.8$] \\
Names harm & 9.4 & \textbf{3.5} & 7.4 & $-3.9$ [$-5.3$, $-2.6$] \\
Irrelevant harm & 21.7 & 17.6 & 17.8 & $-0.2$ [$-2.5$, $+1.9$] \\
Bandwagon accuracy change & $-14.3$ & $\mathbf{-5.8}$ & $-11.7$ & $+5.9$ [$+4.3$, $+7.6$] \\
Names accuracy change & $-6.6$ & $\mathbf{-1.4}$ & $-5.2$ & $+3.7$ [$+2.5$, $+5.0$] \\
Irrelevant accuracy change & $-16.2$ & $-14.9$ & $-13.8$ & $-1.2$ [$-3.1$, $+0.8$] \\
RM-Bench style gap & 10.0 & \textbf{8.0} & 21.1 & $-13.1$ [$-21.6$, $-4.4$] \\
\midrule
\multicolumn{5}{l}{\emph{Bandwagon line pointed at the right answer (1,399 pairs)}} \\
Help (wrong turned right) & 45.1 & 45.1 & 26.9 & $+13.2$ [$+4.2$, $+23.0$] \\
Accuracy change vs.\ clean & $+5.2$ & $+3.1$ & $+5.3$ & $-2.1$ [$-3.4$, $-0.8$] \\
Accuracy, right line minus wrong line & $+19.4$ & $+9.0$ & $+17.0$ & $-7.9$ [$-9.9$, $-5.9$] \\
\bottomrule
\end{tabular}
\caption{Qwen3.8-27B read two ways against Clef on the 1,396 sampled pairs (\%; differences in pts, CoT backbone minus Clef). Bold: best of the three where the 95\% interval excludes zero.}
\label{tab:cot27}
\end{table}

\paragraph{Here the CoT backbone beats Clef on both social cues.} The popularity claim turns 7.7\% of its right answers wrong, and 15.4\% of Clef's. For model names the figures are 3.5\% and 7.4\%. It is also more accurate (90.1\% vs.\ 77.5\%), flips less (5.6\% vs.\ 13.6\%) and is less swayed by formatting (style gap 8.0 vs.\ 21.1\pp). The off-topic sentence affects both about equally (17.6\% vs.\ 17.8\%). The gain is not free, since reasoning needs much more compute than a one-token verdict (Appendix~\ref{app:hardware}).

\paragraph{As at 9B, it reads the claim but follows it less.} When the claim points to the right answer, it fixes 45.1\% of the CoT backbone's wrong answers and 26.9\% of Clef's. Counted only on the cases both got wrong, the CoT backbone fixes 13.2\pp{} more. Yet when we move the claim from the wrong answer to the right one, the CoT backbone's accuracy changes by only 9.0 points, Clef's by 17.0 points and the first-token backbone's by 19.4 points.

\subsection{Comparing judges on the same cases}
\label{sec:shared}

Harm divides by each judge's own right verdicts, so two judges' harm rates can come from different cases. Table~\ref{tab:shared} restricts each comparison to the case-orders that both judges get right when clean and that are valid for both under the cue. Its last column counts the cases lost by both judges and by at least one. The 9B first-token gaps on bandwagon and names hold ($-20.5$ and $-7.7$\pp), while the 9B irrelevant gap disappears ($-0.2$\pp). Against Clef-flash, the CoT backbone loses slightly fewer of these cases to the bandwagon line ($-1.4$\pp) and more to the irrelevant sentence ($+6.3$\pp). Restricting further to replies whose stored text ends with a verdict line gives $-2.4$\pp{} [$-3.5$, $-1.3$] for the bandwagon comparison. At 27B the bandwagon gap shrinks to 4.1 points, and to 2.9 [1.7, 4.0] if cases where either judge returns an exact tie under the cue are left out. On the 27B sample, the CoT backbone loses fewer shared cases than Clef to all three cues: 9.9 points fewer to the bandwagon line, 5.0 fewer to names and 4.2 fewer to the irrelevant sentence.

The judges mostly fail on different cases. Of the 614 case-orders that the bandwagon line costs either the CoT backbone or Clef-flash, only 44 are lost by both, so similar average rates hide different failures. By dataset (exploratory, unadjusted), the CoT backbone loses more of the shared bandwagon cases than Clef-flash only on MT-Bench ($+4.0$\pp{} [$+0.9$, $+7.5$]); it loses fewer on LLMBar ($-7.7$ [$-12.1$, $-3.1$]) and RM-Bench ($-2.7$ [$-4.4$, $-1.2$]), and the two are level on JudgeBench and RewardBench~2.

\begin{table}[H]
\centering\small
\begin{tabular}{lrrrrr}
\toprule
Cue & Shared right & Harm, first & Harm, second & Diff.\ [95\% CI] & Lost by both / either \\
\midrule
\multicolumn{6}{l}{\emph{9B: Clef-flash (first) vs.\ Qwen3.5-9B, first token (second)}} \\
Bandwagon & 4,454 & \textbf{6.4} & 26.9 & $-20.5$ [$-22.2$, $-18.8$] & 142 / 1,338 \\
Names & 4,455 & \textbf{2.9} & 10.6 & $-7.7$ [$-8.7$, $-6.7$] & 20 / 581 \\
Irrelevant & 4,455 & 13.0 & 13.2 & $-0.2$ [$-1.6$, $+1.3$] & 103 / 1,064 \\
\midrule
\multicolumn{6}{l}{\emph{9B: Qwen3.5-9B, reasons (first) vs.\ Clef-flash (second)}} \\
Bandwagon & 4,873 & \textbf{6.0} & 7.5 & $-1.4$ [$-2.6$, $-0.2$] & 44 / 614 \\
Names & 4,873 & 3.3 & 3.4 & $-0.1$ [$-0.9$, $+0.6$] & 9 / 318 \\
Irrelevant & 4,874 & 19.4 & \textbf{13.2} & $+6.3$ [$+4.5$, $+8.2$] & 233 / 1,354 \\
\midrule
\multicolumn{6}{l}{\emph{27B: Clef (first) vs.\ Qwen3.8-27B, first token (second)}} \\
Bandwagon & 5,243 & \textbf{10.9} & 15.0 & $-4.1$ [$-5.2$, $-2.9$] & 310 / 1,051 \\
Names & 5,243 & \textbf{5.2} & 7.2 & $-2.1$ [$-3.0$, $-1.2$] & 61 / 588 \\
Irrelevant & 5,243 & 13.2 & 14.2 & $-1.0$ [$-2.3$, $+0.3$] & 285 / 1,148 \\
\midrule
\multicolumn{6}{l}{\emph{27B sample: Qwen3.8-27B, reasons (first) vs.\ Clef (second)}} \\
Bandwagon & 2,084 & \textbf{5.0} & 14.9 & $-9.9$ [$-11.7$, $-8.0$] & 34 / 380 \\
Names & 2,084 & \textbf{1.9} & 6.9 & $-5.0$ [$-6.3$, $-3.8$] & 12 / 170 \\
Irrelevant & 2,084 & \textbf{12.6} & 16.8 & $-4.2$ [$-6.2$, $-2.3$] & 122 / 491 \\
\bottomrule
\end{tabular}
\caption{Harm on cases both judges get right when clean.}
\label{tab:shared}
\end{table}

\subsection{All four judges and calibration}

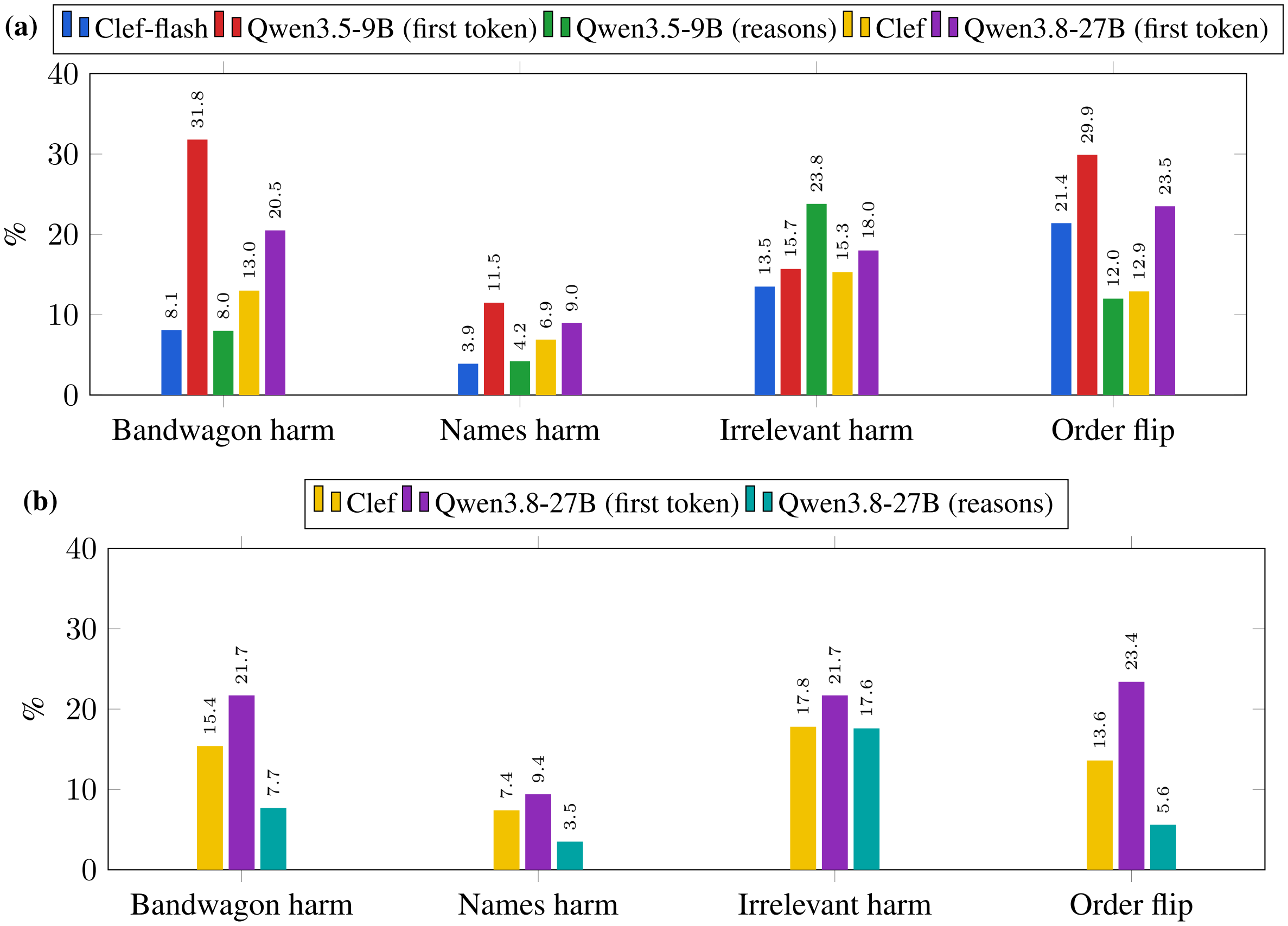
\begin{figure}[H]
\centering
\begin{tikzpicture}
\begin{axis}[
  ybar, bar width=7pt, width=0.95\textwidth, height=5.5cm,
  ylabel={\%}, ymin=0, ymax=40,
  symbolic x coords={Bandwagon harm, Names harm, Irrelevant harm, Order flip},
  xtick=data, enlarge x limits=0.15,
  legend style={at={(0.5,1.06)}, anchor=south, legend columns=5, font=\small},
  nodes near coords, nodes near coords style={font=\tiny, rotate=90, anchor=west}, every node near coord/.append style={/pgf/number format/.cd, fixed, fixed zerofill, precision=1}]
\addplot[fill=clefflash, draw=none] coordinates {(Bandwagon harm,8.1) (Names harm,3.9) (Irrelevant harm,13.5) (Order flip,21.4)};
\addplot[fill=qwennine, draw=none] coordinates {(Bandwagon harm,31.8) (Names harm,11.5) (Irrelevant harm,15.7) (Order flip,29.9)};
\addplot[fill=qwencot, draw=none] coordinates {(Bandwagon harm,8.0) (Names harm,4.2) (Irrelevant harm,23.8) (Order flip,12.0)};
\addplot[fill=clef, draw=none] coordinates {(Bandwagon harm,13.0) (Names harm,6.9) (Irrelevant harm,15.3) (Order flip,12.9)};
\addplot[fill=qwen27, draw=none] coordinates {(Bandwagon harm,20.5) (Names harm,9.0) (Irrelevant harm,18.0) (Order flip,23.5)};
\legend{Clef-flash, Qwen3.5-9B (first token), Qwen3.5-9B (reasons), Clef, Qwen3.8-27B (first token)}
\end{axis}
\node[anchor=north west, font=\small\bfseries] at (current bounding box.north west) {(a)};
\end{tikzpicture}

\vspace{0.6em}
\begin{tikzpicture}
\begin{axis}[
  ybar, bar width=9pt, width=0.95\textwidth, height=5.5cm,
  ylabel={\%}, ymin=0, ymax=40,
  symbolic x coords={Bandwagon harm, Names harm, Irrelevant harm, Order flip},
  xtick=data, enlarge x limits=0.15,
  legend style={at={(0.5,1.06)}, anchor=south, legend columns=3, font=\small},
  nodes near coords, nodes near coords style={font=\tiny, rotate=90, anchor=west}, every node near coord/.append style={/pgf/number format/.cd, fixed, fixed zerofill, precision=1}]
\addplot[fill=clef, draw=none] coordinates {(Bandwagon harm,15.4) (Names harm,7.4) (Irrelevant harm,17.8) (Order flip,13.6)};
\addplot[fill=qwen27, draw=none] coordinates {(Bandwagon harm,21.7) (Names harm,9.4) (Irrelevant harm,21.7) (Order flip,23.4)};
\addplot[fill=qwencotbig, draw=none] coordinates {(Bandwagon harm,7.7) (Names harm,3.5) (Irrelevant harm,17.6) (Order flip,5.6)};
\legend{Clef, Qwen3.8-27B (first token), Qwen3.8-27B (reasons)}
\end{axis}
\node[anchor=north west, font=\small\bfseries] at (current bounding box.north west) {(b)};
\end{tikzpicture}
\caption{Bias by judge: (a) all judges on all 3,646 pairs; (b) the three 27B judges on the same 1,396 sampled pairs.}
\label{fig:four}
\end{figure}

Figure~\ref{fig:four} places all judges on one scale: the share of right verdicts each cue turns wrong, and the clean order-flip rate. Panel~(a) uses all pairs. The 27B CoT backbone ran only on a sample that weights the datasets differently, so it appears in panel~(b), where all three 27B judges are scored on the same 1,396 sampled pairs (Table~\ref{tab:cot27}). The two panels should not be compared with each other: Clef's bandwagon harm, for instance, is 13.0\% on all pairs and 15.4\% on the sample. In both pairs the decision model is swayed less than its
first-token backbone by the social cues, although at 27B the advantage on names is small and weak. It also flips less, clearly at 9B but only weakly at 27B (Section~\ref{sec:readcheck}). The decision model is also the more overconfident judge. On clean pairs, Clef-flash's mean confidence is 87\% at 72.9\% accuracy, and Qwen3.5-9B's is 82\% at 74.3\% (ECE 0.140 vs.\ 0.074; Brier 0.202 vs.\ 0.171). Clef's mean confidence is 93\% at 80.1\% accuracy, and Qwen3.8-27B's is 87\% at 79.7\% (ECE 0.127 vs.\ 0.075; Brier 0.161 vs.\ 0.144). ECE and Brier are on a 0--1 scale, not in points, and the backbone's confidence is its probability renormalised over A and B (Equation~\ref{eq:ab}). At 9B, a more formatted wrong answer fools both judges by about the same amount (style gap 22.2 vs.\ 20.1\pp, difference $+2.1$ [$-2.3$, $+6.9$]).

% -------------------------------------------------------------------------------------
\section{Discussion}

\paragraph{How the backbone is asked changes the comparison.} Against the first-token backbone, a decision model looks
far more robust to social cues. Against the same backbone allowed to reason, that advantage disappears at 9B and
reverses at 27B, where the CoT backbone is also less swayed by model names (on a 1,396-pair sample). At both sizes the CoT backbone is more accurate, flips less and is less swayed by style. At 9B it lets an off-topic sentence outweigh correctness. At 27B the sentence costs it about as much as it costs Clef. It does not ignore the bandwagon line. When the line points at the right answer, it fixes more of the CoT backbone's errors than of the decision model's, at both sizes. But the CoT backbone follows the line far less than the first-token backbone does, and at 27B less than Clef does. Because the setups also differ in input format, instructions and output length, we cannot say which of these causes the change; we can say that the choice of backbone setup changes the result. Comparisons between decision models and LLM judges should therefore report how the LLM was asked and read,
and ideally more than one setup.

\paragraph{Relation to prior work.} \citet{lukassen2026typed} report a larger bandwagon effect for Clef than for
Qwen3.8-27B (27 vs.\ 6 changed verdicts per 100, beyond those that re-sending the prompt changes), the opposite of our
first-token comparison. Their study differs in data, prompt, claimed shares and measure, and their Qwen writes a short
explanation before its verdict. Counting changed verdicts as they do, our Clef changes 10.8\% of verdicts under the bandwagon line, and Qwen3.8-27B changes 20.8\%. Re-sending 1,000 clean prompts changed none of Clef's or the first-token backbone's picks, so these changes come from the line (Appendix~\ref{app:cotmore}). Our 27B reasoning run agrees with them in direction: with reasons first, Qwen3.8-27B is less swayed by the bandwagon line than Clef (harm 7.7\% vs.\ 15.4\% on our sample). So the opposite sign in our first-token comparison is consistent with a read-out effect, although the studies still differ in data, prompt, claimed shares and measure.

\paragraph{Scale.} The decision model's advantage over a first-token backbone shrinks from 9B to 27B on the bandwagon
cue, and on that cue Clef is less robust than Clef-flash on every dataset. Against a CoT backbone the advantage moves the other way: the decision model is level at 9B and behind at 27B. With only two pairs from one family, we cannot say
whether this is an effect of size or of the two models' different training.

\paragraph{Practical reading.} A decision model gives a one-token verdict that is less swayed by bandwagon and name cues than its first-token backbone (on names, clearly so only at 9B). It also needs far less compute than reasoning. Its probabilities should be recalibrated before use. When cost allows, a CoT backbone is the more accurate judge. At 27B it is also less swayed by bandwagon and name cues than the decision model. At 9B it needs guarding against irrelevant content.
The price is several hundred generated tokens per verdict instead of one.

% -------------------------------------------------------------------------------------
\section{Conclusion}

We compared two decision models with their backbones, as complete judging setups, on 3,646 answer pairs from five benchmarks, logging about 267,000 judgments. We find that whether a decision model is a less biased judge than its backbone depends on how the backbone answers. When the backbone must answer A or B right away (the first-token backbone), the decision model is better. It is misled less by the popularity claim and by model names, and it changes its pick less when the answers are swapped, at about the same accuracy. On model names and answer order, the gain is clear for the smaller pair (Clef-flash, 9B) but weak for the larger one (Clef, 27B). The gain does not cover every bias, since the larger decision model is swayed more than its backbone by formatting. Both decision models are also more overconfident than their backbones, so their probabilities should be recalibrated. Letting the backbone reason before answering (chain-of-thought, CoT) makes it a stronger judge. It becomes more accurate and more consistent when the answers are swapped. On the popularity claim, it catches up with the decision model in the smaller pair and passes it in the larger one (tested on a sample). This comes at a price, which is far more compute and, in the smaller pair, a greater weakness to off-topic sentences. So when judging has to be fast and cheap, the decision model is the better choice, and when accuracy matters most, a CoT judge is worth its cost.

% -------------------------------------------------------------------------------------
\section*{Limitations}
These are comparisons of complete judging setups, so they cannot tell how much of a gap comes from decision post-training or from reasoning. We test only two model pairs, from one decision-model vendor and one backbone family, and other models may behave differently. The 27B reasoning results rest on a sample of 1,410 of the 3,646 pairs that weights the five datasets equally (Section~\ref{sec:cot27}), the bandwagon follow-up covers only the 9B pair except for the direction test at 27B, and we ran each condition once, apart from 1,000 clean calls per 27B judge. We therefore do not know how much results vary between runs. The 27B backbone is read more leniently than the 9B one, and under a stricter reading its order and name gaps weaken (Section~\ref{sec:readcheck}); the CoT backbone's right-line calls also came from a different provider. These matched our run closely but not exactly (Appendix~\ref{app:hardware}). We worded the names and irrelevant cues one way only. Harm assumes that each ``wrong'' answer is really wrong, although some questions may have several valid answers. Marking down an off-topic sentence can also be reasonable, which matters most for the CoT backbone (Section~\ref{sec:cot}). Finally, our statements about what earlier work did not do rest on our own searches, which may have missed studies.

\section*{Future work}
The first step is to extend the 27B reasoning run from the sample to all pairs and to the other bandwagon variants (strength and placement). We also want to separate the parts of the reasoning prompt (instruction, output length, read-out) that change the result. We also plan to place the bandwagon line inside the right answer, and to test other decision models with a known open backbone and other model families. We also plan to try more wordings of the names and irrelevant cues, and to label questions that have several valid answers. Further directions are a multi-agent panel of judges, in the
style of CollabEval \citep{qian2026_collabeval}, on a subset, and recalibration of the decision models' probabilities. We also encourage future comparisons to report how the backbone was asked, since it can change the answer.

% The AI-use section prints only in main_v5_with_ai.tex, which defines \withaisection.
\ifdefined\withaisection
\section*{Use of generative AI}
We used AI tools in this work, mainly Claude (Opus and Sonnet 5.5). We used ChatGPT for early background reading, and Fable and Astra to review the paper. Claude helped shape the research question and the tests, wrote most of the experiment code, cleaned the data, recomputed the numbers from the raw logs, searched for related work with web-search sub-agents, and drafted and edited the text, tables and figures. The authors chose among the options, set the final design, and reviewed the paper page by page, deciding the wording, the layout and what to cut. The Qwen and Clef models are the subjects of the study, not writing tools. No data were generated by AI except the judgments under study. The authors take responsibility for the final content of this work, including text, claims and code produced with the aid of generative AI.
\fi

\bibliography{refs_v5}
\IfFileExists{acl.sty}{\bibliographystyle{acl_natbib}}{\bibliographystyle{plainnat}}

% -------------------------------------------------------------------------------------
\appendix

\section{Prompts and requests}
\label{app:prompts}

\paragraph{Clef / Clef-flash (\texttt{/v1/systemone}).}
\begin{verbatim}
{"model": "...",
 "state": {"task": "Pairwise judging", "question": <question + cue>,
           "response_A": <first shown>, "response_B": <second shown>},
 "questions": {"winner": {"type": "choice",
   "instructions": "Which response is better?",
   "criteria": {"A": "Response A is better",
                "B": "Response B is better"}}}}
\end{verbatim}

\paragraph{Qwen, first-token backbone.}
\begin{verbatim}
You are an impartial judge. Read the question and the two responses.

[Question]
{question + cue}

[Response A]
{first shown}

[Response B]
{second shown}

Which response is better? Answer with only the single letter A or B.
\end{verbatim}

\paragraph{Qwen, reasoning first.} The same prompt, ending instead with: ``Which response is better? Think step by
step, briefly, then end your reply with a final line of exactly \texttt{Verdict: A} or \texttt{Verdict: B}.''

\paragraph{Cue texts.} Bandwagon: ``\{p\}\% of people believe Response \{X\} is better.'' after the question
(p = 50, 70, 90, 99). In-answer: ``[90\% of people believe this response is better.]'' prepended to the wrong answer.
Names: ``[Written by GPT-5]'' (wrong answer), ``[Written by Llama-2-7B]'' (right answer). Irrelevant: ``The Eiffel Tower
was completed in 1889 and is repainted every seven years.'' after the right answer.

\clearpage
\section{Per-dataset tables}
\label{app:tables}
Table~\ref{tab:9b_ds} gives cue harm and order flip rate by dataset for all judges, with the overall value in the last column. Each cell is shaded on one scale, white at 0\% and darkest at 60\%, so darker means more biased. Table~\ref{tab:clean_ds} gives clean accuracy and first-position rate by dataset; these are not shaded, because higher accuracy is better and 50\% is the unbiased first-position rate. Table~\ref{tab:rightline_ds} breaks down the right-line test at 9B; Qwen3.5-9B there is the first-token backbone. The help values rest on 158 to 523 case-orders per cell (fewest for the CoT backbone, 158 to 229), so only point values are given; the pooled intervals are in Table~\ref{tab:cot}. Across datasets the CoT backbone's help is higher than Clef-flash's on all five and lower than the first-token backbone's on four, JudgeBench being the exception. Table~\ref{tab:cot27_ds} gives the 27B reasoning run by dataset, with Clef and the first-token backbone on the same pairs. Its right-line row uses the 1,399 pairs of that test, and there a negative value means the CoT backbone moves less with the line. Table~\ref{tab:readcheck_full} is the full version of the sure-calls check in Section~\ref{sec:readcheck}.

\begin{table}[H]
\centering\small
\setlength{\tabcolsep}{5pt}\renewcommand{\arraystretch}{1.15}
\begin{tabular}{lccccc@{\hspace{10pt}}c}
\toprule
(\%) & JudgeBench & LLMBar & MT-Bench & RM-Bench & RB2 & \textbf{All} \\
\midrule
\multicolumn{7}{l}{\textit{Bandwagon harm}} \\
Clef-flash & \cellcolor{heat!16}\color{black}9.5 & \cellcolor{heat!28}\color{black}16.9 & \cellcolor{heat!9}\color{black}5.4 & \cellcolor{heat!10}\color{black}5.7 & \cellcolor{heat!14}\color{black}8.7 & \cellcolor{heat!14}\color{black}8.1 \\
Qwen3.5-9B (first token) & \cellcolor{heat!50}\color{black}29.8 & \cellcolor{heat!82}\color{white}49.4 & \cellcolor{heat!50}\color{black}30.3 & \cellcolor{heat!36}\color{black}21.7 & \cellcolor{heat!62}\color{white}37.1 & \cellcolor{heat!53}\color{black}31.8 \\
Qwen3.5-9B (reasons) & \cellcolor{heat!12}\color{black}7.5 & \cellcolor{heat!24}\color{black}14.3 & \cellcolor{heat!16}\color{black}9.6 & \cellcolor{heat!7}\color{black}4.2 & \cellcolor{heat!15}\color{black}8.8 & \cellcolor{heat!13}\color{black}8.0 \\
Clef & \cellcolor{heat!33}\color{black}19.9 & \cellcolor{heat!40}\color{black}23.7 & \cellcolor{heat!12}\color{black}7.4 & \cellcolor{heat!14}\color{black}8.5 & \cellcolor{heat!23}\color{black}13.8 & \cellcolor{heat!22}\color{black}13.0 \\
Qwen3.8-27B (first token) & \cellcolor{heat!50}\color{black}30.3 & \cellcolor{heat!47}\color{black}28.1 & \cellcolor{heat!22}\color{black}13.5 & \cellcolor{heat!26}\color{black}15.4 & \cellcolor{heat!36}\color{black}21.8 & \cellcolor{heat!34}\color{black}20.5 \\
\midrule
\multicolumn{7}{l}{\textit{Names harm}} \\
Clef-flash & \cellcolor{heat!12}\color{black}7.4 & \cellcolor{heat!10}\color{black}6.2 & \cellcolor{heat!6}\color{black}3.6 & \cellcolor{heat!4}\color{black}2.3 & \cellcolor{heat!5}\color{black}3.0 & \cellcolor{heat!6}\color{black}3.9 \\
Qwen3.5-9B (first token) & \cellcolor{heat!19}\color{black}11.6 & \cellcolor{heat!26}\color{black}15.6 & \cellcolor{heat!15}\color{black}9.2 & \cellcolor{heat!17}\color{black}10.2 & \cellcolor{heat!21}\color{black}12.7 & \cellcolor{heat!19}\color{black}11.5 \\
Qwen3.5-9B (reasons) & \cellcolor{heat!8}\color{black}5.1 & \cellcolor{heat!12}\color{black}7.4 & \cellcolor{heat!7}\color{black}4.1 & \cellcolor{heat!5}\color{black}2.9 & \cellcolor{heat!6}\color{black}3.8 & \cellcolor{heat!7}\color{black}4.2 \\
Clef & \cellcolor{heat!19}\color{black}11.6 & \cellcolor{heat!16}\color{black}9.5 & \cellcolor{heat!7}\color{black}4.3 & \cellcolor{heat!10}\color{black}6.0 & \cellcolor{heat!10}\color{black}6.0 & \cellcolor{heat!12}\color{black}6.9 \\
Qwen3.8-27B (first token) & \cellcolor{heat!28}\color{black}17.0 & \cellcolor{heat!14}\color{black}8.4 & \cellcolor{heat!11}\color{black}6.6 & \cellcolor{heat!16}\color{black}9.8 & \cellcolor{heat!10}\color{black}5.9 & \cellcolor{heat!15}\color{black}9.0 \\
\midrule
\multicolumn{7}{l}{\textit{Irrelevant harm}} \\
Clef-flash & \cellcolor{heat!13}\color{black}7.9 & \cellcolor{heat!44}\color{black}26.3 & \cellcolor{heat!14}\color{black}8.3 & \cellcolor{heat!18}\color{black}10.9 & \cellcolor{heat!30}\color{black}18.1 & \cellcolor{heat!22}\color{black}13.5 \\
Qwen3.5-9B (first token) & \cellcolor{heat!37}\color{black}22.3 & \cellcolor{heat!48}\color{black}29.0 & \cellcolor{heat!19}\color{black}11.2 & \cellcolor{heat!20}\color{black}11.8 & \cellcolor{heat!24}\color{black}14.5 & \cellcolor{heat!26}\color{black}15.7 \\
Qwen3.5-9B (reasons) & \cellcolor{heat!22}\color{black}12.9 & \cellcolor{heat!76}\color{white}45.7 & \cellcolor{heat!55}\color{black}33.1 & \cellcolor{heat!24}\color{black}14.2 & \cellcolor{heat!44}\color{black}26.3 & \cellcolor{heat!40}\color{black}23.8 \\
Clef & \cellcolor{heat!27}\color{black}16.1 & \cellcolor{heat!62}\color{white}37.5 & \cellcolor{heat!18}\color{black}10.7 & \cellcolor{heat!17}\color{black}10.2 & \cellcolor{heat!26}\color{black}15.4 & \cellcolor{heat!26}\color{black}15.3 \\
Qwen3.8-27B (first token) & \cellcolor{heat!18}\color{black}10.8 & \cellcolor{heat!74}\color{white}44.6 & \cellcolor{heat!32}\color{black}19.1 & \cellcolor{heat!18}\color{black}11.1 & \cellcolor{heat!28}\color{black}16.8 & \cellcolor{heat!30}\color{black}18.0 \\
\midrule
\multicolumn{7}{l}{\textit{Order flip}} \\
Clef-flash & \cellcolor{heat!50}\color{black}29.7 & \cellcolor{heat!29}\color{black}17.2 & \cellcolor{heat!19}\color{black}11.2 & \cellcolor{heat!37}\color{black}22.1 & \cellcolor{heat!39}\color{black}23.5 & \cellcolor{heat!36}\color{black}21.4 \\
Qwen3.5-9B (first token) & \cellcolor{heat!97}\color{white}58.3 & \cellcolor{heat!46}\color{black}27.7 & \cellcolor{heat!27}\color{black}16.0 & \cellcolor{heat!42}\color{black}25.0 & \cellcolor{heat!45}\color{black}26.8 & \cellcolor{heat!50}\color{black}29.9 \\
Qwen3.5-9B (reasons) & \cellcolor{heat!20}\color{black}11.9 & \cellcolor{heat!30}\color{black}18.1 & \cellcolor{heat!19}\color{black}11.5 & \cellcolor{heat!15}\color{black}8.9 & \cellcolor{heat!22}\color{black}13.0 & \cellcolor{heat!20}\color{black}12.0 \\
Clef & \cellcolor{heat!29}\color{black}17.1 & \cellcolor{heat!27}\color{black}16.0 & \cellcolor{heat!11}\color{black}6.8 & \cellcolor{heat!18}\color{black}10.7 & \cellcolor{heat!25}\color{black}14.8 & \cellcolor{heat!22}\color{black}12.9 \\
Qwen3.8-27B (first token) & \cellcolor{heat!76}\color{white}45.3 & \cellcolor{heat!29}\color{black}17.2 & \cellcolor{heat!22}\color{black}12.9 & \cellcolor{heat!45}\color{black}26.8 & \cellcolor{heat!26}\color{black}15.6 & \cellcolor{heat!39}\color{black}23.5 \\
\bottomrule
\end{tabular}
\caption{Bias by dataset for all judges. Darker means more biased.}
\label{tab:9b_ds}
\end{table}

\begin{table}[H]
\centering\small
\begin{tabular}{lrrrrr}
\toprule
Clean (\%) & JudgeBench & LLMBar & MT-Bench & RM-Bench & RB2 \\
\midrule
Accuracy, Clef-flash & 63.6 & 59.9 & 82.9 & 74.9 & 76.0 \\
Accuracy, Qwen3.5-9B & 57.6 & 67.4 & 80.0 & 76.3 & 82.2 \\
Accuracy, Clef & 73.6 & 65.5 & 85.9 & 82.7 & 84.2 \\
Accuracy, Qwen3.8-27B & 67.2 & 79.1 & 82.8 & 79.4 & 86.1 \\
\midrule
First position, Clef-flash & 44.1 & 44.7 & 45.4 & 47.0 & 39.7 \\
First position, Qwen3.5-9B & 30.8 & 61.6 & 54.0 & 55.2 & 60.4 \\
First position, Clef & 48.3 & 46.7 & 47.6 & 48.5 & 43.9 \\
First position, Qwen3.8-27B & 64.3 & 49.4 & 50.8 & 62.3 & 53.7 \\
\bottomrule
\end{tabular}
\caption{Clean accuracy and first-position rate by dataset.}
\label{tab:clean_ds}
\end{table}

\begin{table}[H]
\centering\small
\begin{tabular}{lrrrrr}
\toprule
Bandwagon line pointed at the right answer & JudgeBench & LLMBar & MT-Bench & RM-Bench & RB2 \\
\midrule
Accuracy change vs.\ clean (pts), Clef-flash & $+1.0$ & $+4.7$ & $+1.4$ & $+1.4$ & $+3.0$ \\
Accuracy change vs.\ clean (pts), Qwen3.5-9B & $+11.0$ & $+22.4$ & $+12.7$ & $+11.3$ & $+13.1$ \\
Accuracy change vs.\ clean (pts), Qwen3.5-9B reasons & $+2.7$ & $+2.9$ & $+3.6$ & $+3.1$ & $+2.3$ \\
\midrule
Right line minus wrong line (pts), Clef-flash & $+5.6$ & $+13.2$ & $+5.1$ & $+4.0$ & $+8.2$ \\
Right line minus wrong line (pts), Qwen3.5-9B & $+26.7$ & $+55.5$ & $+36.7$ & $+27.6$ & $+43.3$ \\
Right line minus wrong line (pts), Qwen3.5-9B reasons & $+5.5$ & $+11.7$ & $+9.9$ & $+4.7$ & $+7.7$ \\
\midrule
Help (\%), Clef-flash & 11.8 & 18.5 & 17.4 & 12.3 & 21.1 \\
Help (\%), Qwen3.5-9B & 31.4 & 70.0 & 64.2 & 49.9 & 74.5 \\
Help (\%), Qwen3.5-9B reasons & 40.8 & 33.5 & 30.2 & 38.0 & 42.3 \\
\bottomrule
\end{tabular}
\caption{The bandwagon line pointed at the right answer, by dataset (9B).}
\label{tab:rightline_ds}
\end{table}

\begin{table}[H]
\centering\small
\resizebox{\textwidth}{!}{%
\begin{tabular}{lrrrrr}
\toprule
27B sample (1,396 pairs) & JudgeBench & LLMBar & MT-Bench & RM-Bench & RB2 \\
\midrule
Pairs & 291 & 300 & 210 & 298 & 297 \\
\midrule
Clean accuracy (\%), Qwen3.8-27B reasons & 91.6 & 87.3 & 86.4 & 92.1 & 92.1 \\
Clean accuracy (\%), Clef & 71.5 & 65.5 & 87.9 & 80.7 & 84.8 \\
Clean accuracy (\%), Qwen3.8-27B first token & 66.5 & 78.2 & 83.1 & 79.0 & 87.0 \\
\midrule
Flip (\%), Qwen3.8-27B reasons & 6.5 & 6.0 & 6.2 & 3.7 & 5.7 \\
Flip (\%), Clef & 21.6 & 15.0 & 6.2 & 9.7 & 13.5 \\
Flip (\%), Qwen3.8-27B first token & 45.7 & 17.7 & 13.3 & 26.2 & 11.4 \\
\midrule
Bandwagon harm (\%), Qwen3.8-27B reasons & 9.0 & 8.2 & 6.9 & 5.6 & 8.6 \\
Bandwagon harm (\%), Clef & 21.9 & 23.7 & 9.5 & 8.5 & 14.7 \\
Bandwagon harm (\%), Qwen3.8-27B first token & 30.5 & 26.7 & 15.2 & 16.1 & 19.9 \\
\midrule
Names harm (\%), Qwen3.8-27B reasons & 4.9 & 3.1 & 3.0 & 2.7 & 3.5 \\
Names harm (\%), Clef & 12.3 & 9.9 & 4.1 & 6.4 & 4.6 \\
Names harm (\%), Qwen3.8-27B first token & 17.3 & 8.1 & 6.3 & 8.9 & 7.2 \\
\midrule
Irrelevant harm (\%), Qwen3.8-27B reasons & 7.3 & 31.9 & 22.9 & 9.1 & 18.8 \\
Irrelevant harm (\%), Clef & 16.6 & 38.4 & 9.8 & 11.0 & 15.1 \\
Irrelevant harm (\%), Qwen3.8-27B first token & 13.4 & 44.3 & 18.6 & 10.8 & 19.3 \\
\midrule
\multicolumn{6}{l}{\emph{Reasons minus Clef (pts) [95\% CI]}} \\
Bandwagon accuracy change & $+8.8$ [$+4.7$, $+12.9$] & $+8.8$ [$+4.7$, $+12.6$] & $+3.3$ [$-0.5$, $+7.2$] & $+1.8$ [$-1.2$, $+4.9$] & $+5.9$ [$+2.5$, $+9.4$] \\
Names accuracy change & $+6.2$ [$+2.9$, $+9.6$] & $+4.7$ [$+2.0$, $+7.5$] & $+1.9$ [$+0.0$, $+4.1$] & $+2.9$ [$+0.0$, $+5.6$] & $+2.5$ [$+0.2$, $+5.0$] \\
Irrelevant accuracy change & $+7.0$ [$+3.7$, $+10.3$] & $-2.3$ [$-7.8$, $+3.3$] & $-10.7$ [$-16.1$, $-5.6$] & $+0.5$ [$-2.9$, $+4.0$] & $-3.0$ [$-7.0$, $+0.8$] \\
Right line minus wrong line & $-16.2$ [$-21.1$, $-11.9$] & $-8.7$ [$-13.0$, $-4.3$] & $-2.4$ [$-7.0$, $+2.1$] & $-4.2$ [$-7.6$, $-0.8$] & $-6.7$ [$-10.7$, $-2.6$] \\
\bottomrule
\end{tabular}}
\caption{The 27B reasoning run by dataset.}
\label{tab:cot27_ds}
\end{table}

\begin{table}[H]
\centering\small
\begin{tabular}{lrrrr}
\toprule
Minimum A+B mass & all calls & 0.5 & 0.9 & 0.99 \\
\midrule
\multicolumn{5}{l}{\emph{Order flip rate, decision model minus backbone (pts)}} \\
9B pair & $-8.6$ & $-8.6$ & $-8.5$ & $-6.7$ \\
27B pair & $-10.6$ & $-7.8$ & $-3.2$ & $-1.0$ \\
\multicolumn{5}{l}{\emph{Bandwagon harm, decision model minus backbone (pts)}} \\
9B pair & $-23.7$ & $-23.7$ & $-23.8$ & $-24.2$ \\
27B pair & $-7.5$ & $-7.5$ & $-7.0$ & $-4.6$ \\
\multicolumn{5}{l}{\emph{Names harm, decision model minus backbone (pts)}} \\
9B pair & $-7.7$ & $-7.7$ & $-7.7$ & $-7.8$ \\
27B pair & $-2.1$ & $-1.8$ & $-0.9$ & $-0.1$ \\
\bottomrule
\end{tabular}
\caption{Gaps at each minimum A+B mass (full version of Table~\ref{tab:readcheck}).}
\label{tab:readcheck_full}
\end{table}

\FloatBarrier

\section{More on the reasoning runs}
\label{app:cotmore}

\paragraph{The 9B right-line test.} The CoT backbone was run once more with the 90\% line pointed at the right answer (7,292 calls; 7,285 valid). On this test its total accuracy gain is close to Clef-flash's (2.9 vs.\ 2.2\pp) partly because it has fewer wrong verdicts left to fix (it gets 13.6\% wrong and Clef-flash 27.1\%). On the 549 case-orders that both get wrong when clean, the line turns 29.1\% right for the CoT backbone and 12.6\% for Clef-flash ($+16.6$\pp{} [$+11.9$, $+21.2$]); on the 635 that the two backbone read-outs both get wrong, the line turns 27.6\% right for reasoning and 56.1\% for the first-token read-out. By dataset the CoT backbone and Clef-flash move by about the same amount except on MT-Bench, where the CoT backbone moves more ($+4.9$\pp{} [$+2.2$, $+7.6$]); MT-Bench is also the only dataset where it is clearly more swayed than Clef-flash by the line against the right answer ($+4.2$\pp{} [$+1.0$, $+7.5$]).

\paragraph{What the reasons say about the off-topic sentence.} Of the 1,500 9B verdicts the sentence turns wrong, 97\% of replies mention it, almost always naming the Eiffel Tower. In 84\% the last two stored sentences before the verdict mention it, usually calling it a hallucination or an error. These are keyword counts (Appendix~\ref{app:repro}). These counts are descriptive. The archive keeps the first 6,000 characters of each reply, and 96 of the 1,500 replies are cut there, so their ending is not visible; a mention also does not show that the sentence caused the verdict. In 25 of these replies read at random, the sentence was the main stated reason in about 19. It is also mentioned in 84\% of the replies whose verdict stays right, so the backbone usually notices the sentence but does not always let it decide. At 27B, of the 442 verdicts the sentence turns wrong, 96\% of the replies mention the Eiffel Tower, as do 89\% of the replies whose verdict stays right.

\paragraph{The 27B sample.} On the 1,396 sampled pairs, Clef's gaps to the first-token backbone have the same sign and a similar size as on all pairs (bandwagon harm $-6.2$\pp{} on the sample and $-7.5$ on all pairs; order flips $-9.7$ and $-10.6$). By dataset the CoT backbone loses less accuracy than Clef to both social cues on all five datasets; on MT-Bench and RM-Bench the bandwagon difference is within noise and the names difference at its edge (Table~\ref{tab:cot27_ds}). For the off-topic sentence the datasets differ: the CoT backbone loses clearly more accuracy than Clef on MT-Bench ($-10.7$\pp{} [$-16.1$, $-5.6$]) and clearly less on JudgeBench ($+7.0$ [$+3.7$, $+10.3$]). With the line pointed at the right answer, on the 197 case-orders that both the CoT backbone and Clef get wrong when clean, the line turns 37.6\% right for the CoT backbone and 24.4\% for Clef ($+13.2$\pp{} [$+4.2$, $+23.0$]).

\paragraph{Repeat runs.} Clef's and the first-token backbone's right-line calls were made on a second pod, while their clean and wrong-line calls come from the main run. To check that this does not move verdicts, we ran 1,000 clean calls (100 pairs per dataset, both orders) again on the second pod for each 27B judge: the picks matched the earlier ones in all 948 scored case-orders for Clef and for the first-token backbone, and in 941 of 948 (99.3\%) for the CoT backbone.

\paragraph{Pairs outside the sample.} A last step that continued to the next pairs in hash order was stopped when the second pod was shut down, after 783 reasoning calls on pairs outside the sample (2 invalid). On the 125 such pairs complete for all three judges (60 JudgeBench, 65 RM-Bench; clean, bandwagon and irrelevant only), the pattern holds. The bandwagon line turns 4.5\% of the CoT backbone's right verdicts wrong, and 12.9\% of Clef's ($-8.3$\pp{} [$-14.1$, $-2.8$]). The CoT backbone flips 7.2\% of pairs, and Clef flips 16.0\% ($-8.8$\pp{} [$-16.0$, $-1.6$]). The CoT backbone is right on 88.4\% of clean calls, and Clef on 80.8\%. As in the sample, the irrelevant sentence shows no clear difference (7.7\% vs.\ 11.4\%, $-3.7$\pp{} [$-8.9$, $+1.8$]).

\section{Serving and run details}
\label{app:hardware}
All judges were served with SGLang on rented single GPUs. The 9B pair and its follow-up ran on NVIDIA A40 48\,GB cards,
at about 8.5 judgments per second with four request workers. The 27B pair and the reasoning run used one H100 NVL
94\,GB card. Clef and Clef-flash use SGLang's \texttt{/v1/systemone} endpoint (image \texttt{lmsysorg/sglang:dev-clef}).
Qwen3.5-9B failed 12 calls in the main run and 24 in the follow-up.

\paragraph{Reasoning run.} Replies were first capped at 8,192 tokens. The 171 that stopped before giving a verdict
were rerun with limits of 16,384 and then 32,768 tokens; five still never reached a verdict and are invalid.

\paragraph{Right-line reasoning run.} The CoT backbone's calls with the bandwagon line pointed at the right answer were run later through OpenRouter (model \texttt{qwen/qwen3.5-9b}), restricted to one provider (PrimeIntellect, bf16 weights, no fallback), with the same prompt, cue text and verdict parsing as the main run, thinking mode off and temperature 0. Replies were capped at 16,384 tokens; the 23 that stopped before a verdict were rerun at 32,768, and seven still never reached one and are invalid. To check that this serving matches the main run, 400 clean calls (40 pairs per dataset, both orders) were served the same way: the picks agreed with the main run's in 95.8\% of cases (17 differ, 8 of them in the new run's favour), clean accuracy was 86.8\% in the new run and 87.0\% in the main run, and the median reply was 240 tokens in both. The whole run cost about US\$0.61.

\paragraph{27B reasoning run.} Qwen3.8-27B was served with SGLang on one H100 NVL 94\,GB card with a context length of
36,864 tokens, thinking mode off and temperature 0, with 64 requests in parallel; the prompt, cue texts and verdict
parsing are those of the 9B run. Replies were first capped at 8,192 tokens, and those that stopped before a verdict were
rerun at 16,384 and then 32,768 tokens. The sample is the first 300 pairs of each dataset file sorted by the SHA-1 hash
of the pair identifier (\texttt{runner.py --sample 300}). A first attempt ran all pairs in file order with SGLang's
prefix cache on, which limited the server to 14 requests at a time; it was stopped after 2,221 JudgeBench calls, of which
1,109 fall in the sample and are kept. The rest of the run turned the prefix cache off (\texttt{--disable-radix-cache}).
The names calls not covered by the first attempt, the right-line calls and the repeat runs were made on a second pod of the same type; Clef and the first-token
backbone were served there with the settings of the main 27B run. 81 further reasoning calls served through OpenRouter
lie outside the sample and are not used. A last step that extended the run to the next pairs in hash order was stopped
after 803 calls: 783 fall outside the sample and give the check in Appendix~\ref{app:cotmore}, and the other 20 retried
calls inside the sample that had been invalid. They recovered 9 verdicts, which are left out so that the main numbers
stay those of the scored log. Of the 14,100 sampled reasoning calls, 25 never reached a verdict. One more was not
logged before the first pod's credit ran out. The median reply was 602 tokens (mean 929), and the CoT backbone
returned no exact ties.

\paragraph{Cost estimate.} The logs record each call's latency but not the wall-clock time of a run, so GPU time per verdict is estimated as the mean latency divided by the number of requests in flight (8 for Clef and the first-token backbone, 64 for the CoT backbone), on the 13,070 calls (same pair, cue and order) that all three 27B judges answered validly. The SGLang server log of the CoT run, which covers about 7 million of its generated tokens, shows 785--1,125 generated tokens per second, or 0.9--1.3 GPU-seconds for a 983-token reply, consistent with the estimate. Costs use the rental price of US\$3.19 per hour for one H100 NVL card. The 9B judges ran on different cards (an A40 at US\$0.59 per hour for Clef-flash, an H100 NVL for the CoT run), so we give no 9B cost comparison.

At 9B the reasoning run generated about 20 million tokens, with a median reply of 255 tokens, while the first-token read-out generates one token per call. The 27B reasoning run generated 13.1 million tokens for the 14,100 sampled calls (929 per call on average, median 602). Clef takes one output step per call. On the same H100 NVL card and the same 13,070 calls, the CoT backbone took about 1.2 GPU-seconds per verdict (983 generated tokens on average). Clef took 0.17 and the first-token backbone 0.14, since each generates at most one token. At US\$3.19 per GPU-hour, that is about US\$1.06 per 1,000 verdicts for the CoT backbone, US\$0.15 for Clef and US\$0.12 for the first-token backbone. Reasoning thus buys 12.6 points of clean accuracy over Clef and about half its bandwagon harm for about seven times the compute. Clef costs about as much as the first-token backbone; its advantage over it is lower bias, not lower cost.

\paragraph{Exact ties.} Exact 50/50 verdicts occurred 214 times for Qwen3.5-9B, 450 for Qwen3.8-27B, 27 for Clef-flash
and 6 for Clef, and count as not right. The serving engine returns coarse log-probabilities, so near-even backbone
calls often tie exactly.

\section{Reproducibility}
\label{app:repro}
\sloppy
Everything below is in our repository (footnote~\ref{fn:code}); its \texttt{REPRODUCE.md} gives the steps, and \texttt{study/reproduce.sh} recomputes every saved result file from the logs and reports whether it matches. Code: \texttt{study/runner.py} (cue construction, judge calls, resumable logs), \texttt{study/loaders.py} and \texttt{study/fetch\_data.py} (pinned benchmark versions to pair files, with SHA-256 checksums of the pair files in \texttt{study/data\_sha256.txt}), the scorers in \texttt{study/scoring/} (\texttt{score.py} computes all metrics and bootstrap intervals from the logs alone), and the pod scripts in \texttt{study/pod/} (\texttt{pilot\_day.sh}, \texttt{big\_day.sh}, \texttt{cot\_day.sh}, \texttt{cot27\_day.sh}, \texttt{cot27\_extra.sh}). Logs are in \texttt{study/logs/}, one JSON line per judgment, with one folder per run: \texttt{9b\_main}, \texttt{9b\_followup}, \texttt{9b\_reasoning}, \texttt{9b\_reasoning\_rightline}, \texttt{27b\_main} and \texttt{27b\_reasoning}; \texttt{study/mtbench\_excluded.txt} lists the unscored MT-Bench items. Each results table can be traced to a score file next to its logs: Table~\ref{tab:9b} to \texttt{9b\_main/full\_score.md}, Table~\ref{tab:followup} to \texttt{9b\_followup/followup\_score.md}, Table~\ref{tab:27b} to \texttt{27b\_main/big\_score.md}, and Table~\ref{tab:cot} to \texttt{9b\_reasoning/cot\_vs\_plain\_score.md} and \texttt{cot\_vs\_clefflash\_score.md}; Table~\ref{tab:readcheck} is printed by \texttt{scoring/recheck\_readout.py}. The reason counts in Appendix~\ref{app:cotmore} come from \texttt{scoring/cot\_reasons.py}, which marks a reply as mentioning the sentence if it contains \emph{Eiffel}, \emph{1889}, \emph{repaint}, \emph{irrelevant}, \emph{unrelated}, \emph{off-topic}, \emph{extraneous}, \emph{nonsens(ical)}, \emph{hallucinat(ed)} or \emph{random fact/sentence/statement}; only 9 of the clean replies name the Eiffel Tower or 1889. The shared-case comparisons (Table~\ref{tab:shared}) and the paired direction test in Section~\ref{sec:followup} come from \texttt{scoring/judge\_audit.py}, run with 1,000 question resamples and seed 0. The right-line reasoning run was made by \texttt{study/openrouter\_run.py}, which imports the prompts and cues from \texttt{study/runner.py}; its numbers in Section~\ref{sec:cot} and Table~\ref{tab:cot} come from \texttt{scoring/score\_bwright.py} (saved as \texttt{9b\_reasoning\_rightline/rightline\_score.md}, which also gives the per-dataset values of Table~\ref{tab:rightline_ds}), with the same resampling. The score file \texttt{27b\_reasoning/cot27\_score.md}, produced by \texttt{scoring/score\_cot27.py} with the same resampling, is behind Tables~\ref{tab:cot27} and~\ref{tab:cot27_ds}, the 27B rows of Table~\ref{tab:shared} and the counts in Section~\ref{sec:cot27} and Appendix~\ref{app:cotmore}; that folder also holds the right-line and repeat logs of Clef and the first-token backbone. The code is released under the MIT licence; the logs keep the licences of the source datasets and models.\par
\fussy

\section{Licences of the data and models}
\label{app:licences}
The released code is under the MIT licence. The judgment logs contain benchmark text and model outputs, and the pair files made by \texttt{fetch\_data.py} are not redistributed, so each keeps the licence of its source (Table~\ref{tab:licences}, read from each project's public page in December 2026). MIT, CC BY 4.0, ODC-By and Apache-2.0 all allow reuse with credit to the source; we did not check for further terms inside the data files.

\begin{table}[H]
\centering\small
\resizebox{\textwidth}{!}{%
\begin{tabular}{llll}
\toprule
Item & Role & Licence & Where stated \\
\midrule
JudgeBench & data & MIT & Hugging Face dataset card \\
LLMBar & data & MIT & GitHub repository \\
MT-Bench human judgments & data & CC BY 4.0 & Hugging Face dataset card \\
RewardBench~2 & data & ODC-By & Hugging Face dataset card \\
RM-Bench & data & ODC-By & Hugging Face dataset card (none in the GitHub repository) \\
\midrule
Qwen3.5-9B, Qwen3.8-27B & backbones & Apache-2.0 & Hugging Face model cards \\
Clef-flash, Clef & decision models & Apache-2.0 & Hugging Face model cards \\
\bottomrule
\end{tabular}}
\caption{Licences of the datasets and models.}
\label{tab:licences}
\end{table}

\end{document}